%% file: main.tex
\documentclass[11pt]{article}

\usepackage[margin=1in]{geometry}
\usepackage[T1]{fontenc}
\usepackage{lmodern}
\usepackage{microtype}
\usepackage{graphicx}
\usepackage{subcaption}
\usepackage{booktabs}
\usepackage{multirow}
\usepackage{makecell}
\usepackage{xcolor}
\usepackage{colortbl}
\usepackage{float}
\usepackage{amsmath,amssymb,mathtools,amsthm}
\usepackage[numbers,square,sort&compress]{natbib}
\usepackage{algorithm}
\usepackage{algorithmic}
\usepackage[font=small,labelfont=bf]{caption}
\usepackage{authblk}
\usepackage[colorlinks=true,linkcolor=blue!60!black,citecolor=blue!60!black,urlcolor=blue!60!black]{hyperref}
\usepackage[capitalize,noabbrev]{cleveref}

\newcommand{\hapc}{\textsc{HAPC}}
\newcommand{\kvzip}{KVzip}
\newcommand{\ea}{Expected Attention}

\title{\textbf{HAPC: History-Aware Probe Correction for\\Query-Agnostic KV Cache Compression}}
\author[]{Shesadree Priyadarshani}
\author[]{Jessica Sena}
\author[]{Parisa Rashidi}
\author[]{Andrea Ramirez Salgado}
\affil[]{University of Florida}
\date{}

\begin{document}
\maketitle

\begin{abstract}
Large language models increasingly answer many questions about the same long document, such as a report, a codebase or a chat history. To do so, they keep an internal memory of the document, the key--value (KV) cache, which grows with the document and can take gigabytes of GPU memory. Compressing this cache once and reusing it for every question saves memory, but it forces a hard choice: what to keep, before any question is known. Current methods make this choice with stand-in objectives, such as how well the model can reconstruct the document, rather than how well it can answer questions about it. We show that this choice is often miscalibrated: \kvzip{}, the strongest such method in our tests, concentrates its memory on a few attention heads that copy text and leaves many others almost empty. We propose \hapc{} (History-Aware Probe Correction), a simple, training-free fix. Before compressing, the model reads the document with five generic questions, such as ``What is this document mainly about?'', whose attention shows where the model looks when it answers questions. \hapc{} uses this signal to correct an existing compression method at exactly the same memory. Across five open models (3B--12B parameters) and four benchmarks, \hapc{} raises \kvzip{}'s average accuracy at 20\% of the original memory from 80.4\% to 89.2\%, for about 10\% extra one-time compute per document. It raises average accuracy for every model we test, with the largest gains on long documents, where compression is hardest. Our analysis also yields a simple lesson: giving every head a small minimum share fixes much of the budget problem, and the probe questions add most by choosing which parts of the document each head keeps.

\end{abstract}

\section{Introduction}
\label{sec:intro}

Large language models (LLMs) can now read contexts of a hundred thousand tokens or more, and they are used to work with long documents, code repositories and conversation histories \citep{grattafiori2024llama3,team2025gemma3,liu-etal-2024-lost,jimenez2024swebench}. This ability has a memory cost. During inference, every token leaves a key and a value vector in every attention layer \citep{vaswani2017attention}, so this key--value (KV) cache grows linearly with the length of the context. Even with grouped-query attention \citep{ainslie2023gqa}, Llama-3.1-8B, with 32 layers and 8 KV heads of dimension 128, stores 128\,KiB of cache per token in 16-bit precision, or 16\,GiB for a full 128K-token context, more than its own 16-bit weights \citep{grattafiori2024llama3}.

The cost matters most when one long context serves many requests. A user may ask several questions about one report, or many users may query the same shared document, and serving systems therefore process a shared context once and reuse its cache across requests \citep{kwon2023vllm}. Recent benchmarks evaluate KV cache compression in exactly this shared-context, multi-request setting \citep{li2025scbench}.

A large body of work reduces this memory by evicting KV entries that are unlikely to be needed, for example by ranking entries by the attention they receive from recent tokens or from an observation window at the end of the prompt \citep{zhang2023h2o,oren2024tova,li2024snapkv,cai2024pyramidkv}, and by splitting the memory budget unevenly across attention heads \citep{feng2024adakv,fu2025headkv,xiao2025duoattention}. Methods that read the end of the prompt, however, implicitly assume that the user's question is already there. When one compressed cache must serve questions that arrive later, the compression has to be \emph{query-agnostic}, and query-aware methods degrade in this multi-query setting \citep{kim2025kvzip}.

Query-agnostic methods replace the missing question with a proxy. \kvzip{} \citep{kim2025kvzip} scores each entry by its importance when the model reconstructs the context and ranks all entries of the cache together, which also decides how much memory each head receives. \ea{} \citep{devoto2025expected} estimates the attention of future queries from activation statistics, and Compactor uses approximate leverage scores \citep{chari2025compactor}. Other work substitutes a surrogate query for the real one, such as a task description with optional few-shot examples \citep{corallo2025beyondrag,park2026taskpress}. In each case the compressor optimizes something other than answering questions. This also shapes how memory is split across heads: in \kvzip{}, the strongest of these methods in our experiments, the split follows the copying objective, concentrates memory on a small set of retrieval heads, leaves many other heads with almost no memory, and can fail badly on long inputs (\cref{sec:prelim}). What is missing is a cheap signal of what answering questions about a document looks like, available before any real question arrives.

\begin{figure}[H]
  \centering
  \includegraphics[width=\linewidth,trim={17.8bp 120.2bp 12bp 165.1bp},clip]{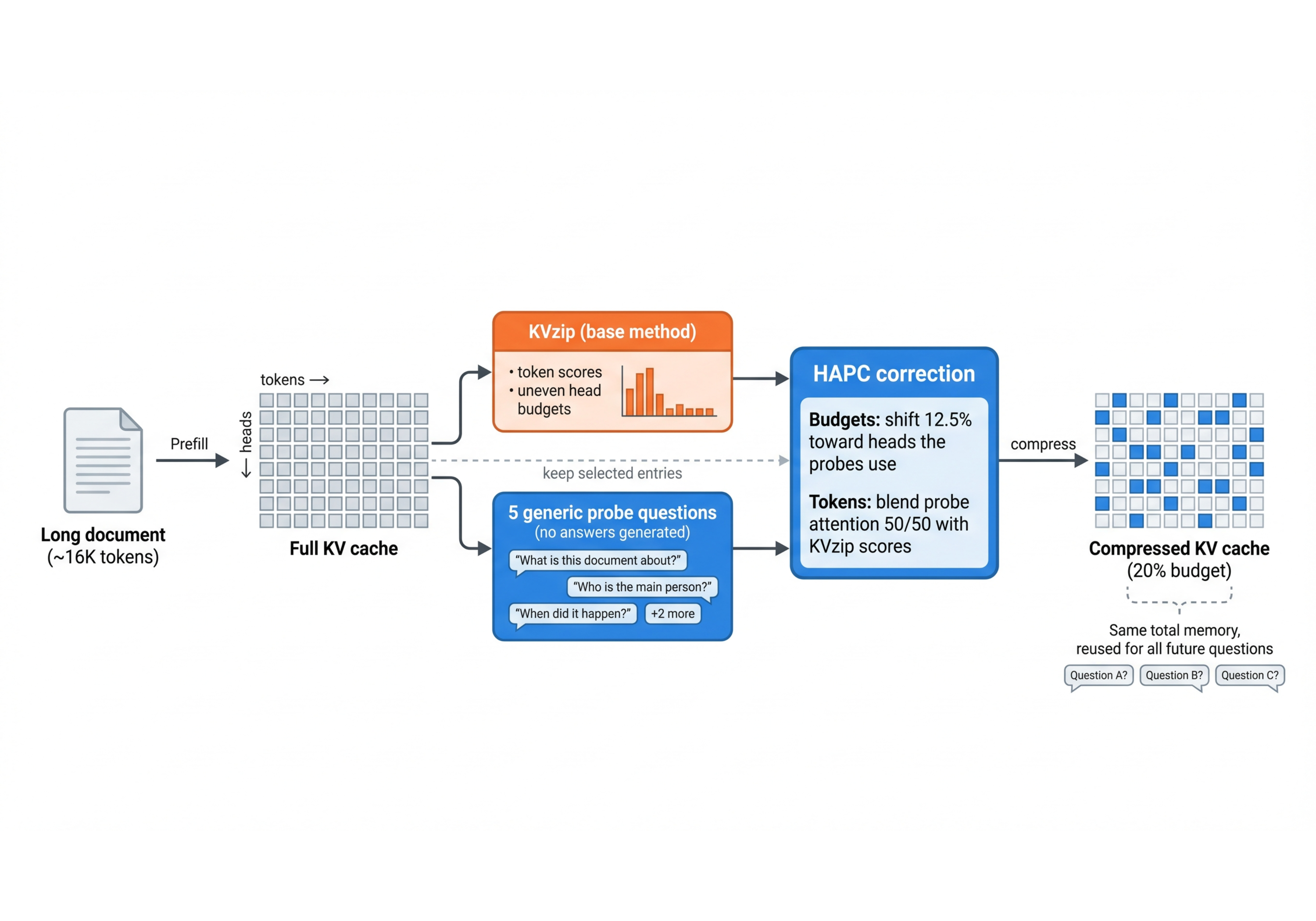}
  \caption{Overview of \hapc{}. A long document is prefilled once into the full KV cache. The base method (\kvzip{}) provides token scores and uneven per-head budgets. Five generic probe questions are run once over the uncompressed cache, without generating answers, and \hapc{} uses their attention to correct both decisions at the same total memory: it shifts 12.5\% of the budget toward the heads the probes use and blends probe attention 50/50 with \kvzip{}'s token scores. Every later question is answered from the same compressed cache. 
  }
  \label{fig:overview}
\end{figure}

We propose \hapc{} (History-Aware Probe Correction), which obtains this signal from a few probe questions that act as a synthetic question history. Before compression, the model reads five fixed, generic questions (e.g., ``What is this document mainly about?'') over the uncompressed cache, without generating answers, and \hapc{} records which heads and tokens they attend to. It then makes two small corrections to an existing compression method at the same total memory: it moves a small share (12.5\%) of each head's budget toward the heads the probes use, and it blends the probe attention into the method's token scores. \hapc{} needs no training, uses the same probes for every document, model and benchmark, and works on top of any method that provides token scores and per-head budgets; the compressed cache is reused for every later question (\cref{fig:overview}).

We evaluate \hapc{} on five instruction-tuned models from three families (Llama, Mistral and Gemma; 3B--12B parameters) and four benchmarks: NQ, SQuAD, and RULER at 4K and 16K tokens. Applied to \kvzip{}, \hapc{} raises mean accuracy on context-dependent questions at a 20\% KV budget from 80.4\% to 89.2\% (\cref{tab:main}); without Mistral-NeMo, the model with the largest gain, the average rises from 83.7\% to 89.0\%. Over 60 model, benchmark and budget settings, \hapc{} is significantly better in 37 and significantly worse in only 2, for a median of 10\% additional one-time compute (\cref{sec:efficiency}). The gains are largest on long contexts, and we report the few settings where \hapc{} does not help (\cref{sec:experiments}). Finally, a probe-free control (\cref{sec:analysis}) shows that much of the budget correction's gain comes from giving \kvzip{}'s nearly empty heads a minimum share, so that the probes' main value lies in choosing which tokens each head keeps.

Our contributions are:
\begin{itemize}
  \item \textbf{Analysis.} We show that \kvzip{}'s per-head budget split, a major source of its accuracy, concentrates on retrieval heads, starves many other heads and can fail on long inputs, also in the authors' own implementation (\cref{sec:prelim,sec:nemo}).
  \item \textbf{Method.} We propose \hapc{}, a training-free correction for any base method that provides token scores and per-head budgets. It uses the same five generic probes for every document, model and benchmark, and keeps the total memory unchanged (\cref{sec:method}).
  \item \textbf{Results.} \hapc{} improves \kvzip{} in most settings across five models, with the largest gains on long contexts, and also improves a second base method, AdaKV with \ea{} (\cref{sec:experiments}). We report where it does not help.
  \item \textbf{Understanding.} A decomposition with a probe-free floor control shows that a minimum share per head recovers most of the budget correction's gain, that the probes' main contribution is the token correction, and that probe-guided budgets add most where \kvzip{}'s split fails; for AdaKV-EA only the token correction helps (\cref{sec:analysis}).
\end{itemize}

\section{Preliminaries}
\label{sec:prelim}

\subsection{Notation and Problem Formulation}
The KV cache is the main memory cost of serving long inputs. Even with grouped-query attention \citep{ainslie2023gqa}, the cache of a single Wikipedia page from our NQ workload (median 16--18K tokens) occupies 1.9--3.0\,GB in 16-bit precision for the four models we study that use full attention in every layer (\cref{tab:cost}). A context of $T$ tokens is prefilled once by a decoder-only LLM with $L$ layers and $H$ key--value heads per layer (with grouped-query attention, several query heads share one KV head). The cache holds one entry per $(\ell, h, i)$. A query-agnostic compressor must choose, before any question is seen, a keep mask $M \in \{0,1\}^{L \times H \times T}$ with $\sum M \approx \rho\, L H T$ for a budget ratio $\rho$ (10\%, 20\% or 30\% in our experiments). The first four tokens of every head are always kept as attention sinks \citep{xiao2024streamingllm}. All later questions are answered from the same compressed cache. Gemma-3 interleaves sliding-window layers, which only keep a short recent window, with full-attention layers \citep{team2025gemma3}; for this model, $L$ counts only the full-attention layers, which are the only layers that are compressed (\cref{sec:setup}).

\subsection{Base Methods as Two Decisions}
We view a base method as two decisions: token scores $p_{\ell,h,i}$ and per-head budgets $b^{\text{base}}_{\ell,h}$ whose total $B=\sum_{\ell,h} b^{\text{base}}_{\ell,h} \approx \rho\, LHT$ follows the base method's own rounding; each head keeps its $b^{\text{base}}_{\ell,h}$ highest-scoring tokens. We study two base methods. \textbf{\kvzip{}} \citep{kim2025kvzip} scores entries by context reconstruction and sets budgets by ranking all $(\ell,h,i)$ entries of the cache together, which gives strongly non-uniform budgets. \textbf{AdaKV with \ea{}} (AdaKV-EA) \citep{feng2024adakv,devoto2025expected} scores entries by expected attention and lets the heads of each layer compete for an equal per-layer share, after protecting each head's top 20\% of its uniform share. Our implementation of the AdaKV allocation is a rebuild whose accuracy is within 1.7 points of the KVPress implementation in every setting (\cref{app:full}).

\subsection{Analysis of \kvzip{}'s Budget Split}
\label{sec:split-analysis}
We use the models and benchmarks of \cref{sec:experiments} to examine the budget decision of \kvzip{}.

\paragraph{Observation 1: the split carries much of \kvzip{}'s accuracy.}
Keeping \kvzip{}'s token scores but giving every head the same budget lowers accuracy at a 20\% budget in 9 of 10 model--dataset pairs, by 1.8--37.7 points (\cref{tab:uniform}); across all budgets the largest drop is 49.3 points. This agrees with earlier evidence that uneven head budgets matter \citep{feng2024adakv,kim2025kvzip}, and it means that a method which discards \kvzip{}'s split also discards much of its strength. The split is not always better: equal budgets win for Mistral-NeMo on NQ at every budget and for Gemma-3-12B at a 10\% budget.

\begin{table}[t]
\centering
\caption{\kvzip{} token scores with equal per-head budgets, minus \kvzip{} (points), at 10 / 20 / 30\% budgets; both methods come from the same run. Negative values mean that \kvzip{}'s uneven split is better.}
\label{tab:uniform}
\small
\begin{tabular}{l cc}
\toprule
Model & NQ & SQuAD \\
\midrule
Llama-3.2-3B   & $-10.8$ / $-1.8$ / $-4.5$ & $-30.3$ / $-37.7$ / $-26.3$ \\
Llama-3.1-8B   & $-43.5$ / $-23.1$ / $-14.8$ & $-49.3$ / $-35.6$ / $-20.8$ \\
Mistral-7B     & $-12.5$ / $-7.8$ / $-3.5$ & $-45.5$ / $-36.0$ / $-24.0$ \\
Mistral-NeMo-12B & $+4.7$ / $+38.8$ / $+17.9$ & $-25.0$ / $-26.0$ / $-18.2$ \\
Gemma-3-12B    & $+6.2$ / $-12.7$ / $-12.3$ & $+16.6$ / $-8.6$ / $-12.2$ \\
\bottomrule
\end{tabular}
\end{table}

\begin{figure}[!htb]
  \centering
  \includegraphics[width=\linewidth]{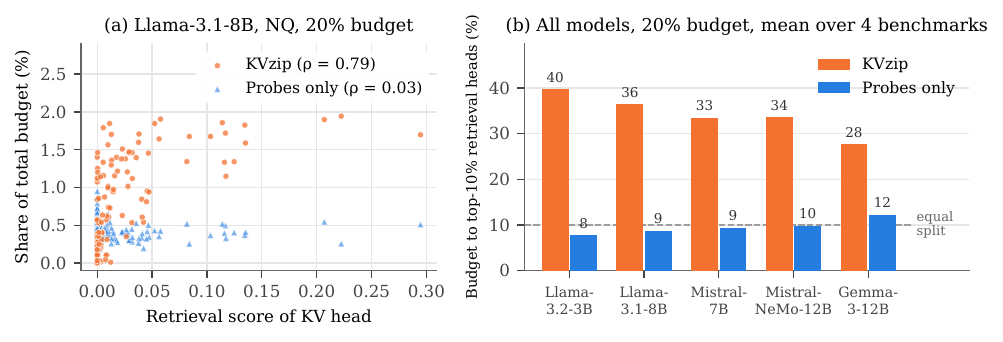}
  \caption{(a) Per-head budget shares against retrieval scores for Llama-3.1-8B on NQ at a 20\% budget (shares averaged over pages; $\rho$ is the Spearman correlation computed per page and averaged). (b) Share of the budget given to the 10\% of heads with the highest retrieval scores, at a 20\% budget and averaged over the four benchmarks. For Gemma-3-12B, only the 64 heads of its eight full-attention layers are compressed, and its top 10\% is 7 heads. Across all budgets and benchmarks, this share is 22--58\% for \kvzip{} and 7--13\% for the probes alone.}
  \label{fig:heads}
\end{figure}

\paragraph{Observation 2: the split concentrates on retrieval heads.}
We score every KV head with a needle-copy test in the spirit of \citet{wu2024retrieval} (\cref{app:baselines}). Across all five models and all benchmarks and budgets, \kvzip{}'s per-head budget shares are strongly rank-correlated with these retrieval scores (Spearman $\rho$ between 0.68 and 0.88, computed per document and averaged), and the 10\% of heads with the highest retrieval scores receive 22--58\% of \kvzip{}'s budget (\cref{fig:heads}). This is consistent with \kvzip{}'s objective: reconstructing the context is a copying task, and copying is what retrieval heads do \citep{wu2024retrieval}. Answering questions may also rely on heads that copying does not reward.

\paragraph{Observation 3: on long inputs the split can fail.}
For Mistral-NeMo on NQ, \kvzip{} retains only 32.1\% of context-dependent answers at a 20\% budget, below \ea{} (62.1\%), and equal budgets outperform it by 38.8 points (\cref{tab:uniform}). The failure is concentrated on long pages: at 16--32K tokens, \kvzip{} retains 7--36\% across the three budgets (\cref{fig:length}). We verify in \cref{sec:nemo} that this is not an artifact of our code: the \kvzip{} authors' implementation fails in the same way.

\paragraph{Takeaway.}
\kvzip{}'s split is usually worth keeping, but it reflects copying rather than answering. A small amount of evidence about what answering looks like, obtained from a few generic questions, may be enough to correct it without replacing it. Because the token scores of a base method may be the larger problem, the same evidence should also be able to correct the token scores.

\section{Method}
\label{sec:method}

\hapc{} adds one step between prefilling and compression (\cref{fig:overview}, \cref{alg:hapc}). It measures the attention of a few probe questions over the uncompressed cache, and uses it to correct the base method's token scores and per-head budgets.

\subsection{Probe Attention}
Let $\mathcal{Q} = (q_1,\dots,q_N)$ be $N=5$ fixed, generic questions (\cref{app:probes}), e.g., ``What is this document mainly about?'' and ``When did the main event happen?''. The same probes are used for every document, model and benchmark. After prefilling the context, each probe is run as a short segment over the \emph{uncompressed} cache; no answer is generated. For layer $\ell$, KV head $h$ and context token $i$ we record
\begin{equation}
  a^{(n)}_{\ell,h,i} \propto \frac{1}{|q_n|\,G} \sum_{t \in q_n} \sum_{g=1}^{G} \operatorname{softmax}\!\Big(\frac{\mathbf{q}_{t,g}^{\top} \mathbf{K}_{\ell,h}}{\sqrt{d}}\Big)_{i},
  \label{eq:probe-attn}
\end{equation}
the attention of the probe's tokens, averaged over its tokens and over the $G$ query heads that share KV head $h$. The softmax runs over the context and the preceding probe tokens (causal masking), and $\mathbf{K}_{\ell,h}$ holds these keys; we keep the entries of the $T$ context tokens and renormalize them to sum to one. For Gemma-3 we use the attention scale of the model's own layers in place of $1/\sqrt{d}$. We compute \cref{eq:probe-attn} with a forward hook that evaluates the softmax only for the probe segment, so fused attention kernels can be used for the prefill; unit tests check it against the model's eager attention (\cref{app:impl}). The probes are combined into a bias-corrected exponential moving average
\begin{equation}
  \bar a = \frac{1-\lambda}{1-\lambda^{N}} \sum_{n=1}^{N} \lambda^{N-n} a^{(n)}, \qquad \lambda = 0.95 .
  \label{eq:ema}
\end{equation}

\subsection{Correcting the Token Scores}
The base scores are converted to per-head ranks so that their scale does not matter, $\tilde p_{\ell,h,i} \propto \operatorname{rank}_i(p_{\ell,h,i})$, normalized to sum to one over $i$. The corrected scores are a convex combination
\begin{equation}
  s_{\ell,h,i} = \alpha_N\, \tilde p_{\ell,h,i} + (1-\alpha_N)\, \bar a_{\ell,h,i},
  \qquad \alpha_N = \frac{n_0}{n_0 + N},
  \label{eq:scores}
\end{equation}
with $n_0 = 5$, so $\alpha_N = 0.5$ for $N=5$ probes. The weight on the base scores shrinks as more probes are used.

\subsection{Correcting the Per-Head Budgets}
The probes also imply a budget split. Let $\hat a_{\ell,h,\cdot}$ be $\bar a_{\ell,h,\cdot}$ restricted to non-sink tokens and renormalized per head. Following the global-competition idea of AdaKV \citep{feng2024adakv}, $b^{\text{probe}}_{\ell,h}$ counts how many of head $(\ell,h)$'s entries fall into the global top-$(B - 4LH)$ entries of $\hat a$, plus its four sinks, so that $\sum_{\ell,h} b^{\text{probe}}_{\ell,h} = B$. The final budgets interpolate between the two splits,
\begin{equation}
  b_{\ell,h} = \operatorname{round}\big((1-\beta_N)\, b^{\text{base}}_{\ell,h} + \beta_N\, b^{\text{probe}}_{\ell,h}\big),
  \qquad \beta_N = \beta\,\frac{N}{N + n'_0},
  \label{eq:budgets}
\end{equation}
with $\beta = 0.25$ and $n'_0 = 5$, i.e., $\beta_N = 0.125$ for five probes: 87.5\% of every head's budget comes from the base method. The rounding preserves the total $B$ exactly, keeps at least the four sinks in every head and never exceeds $T$ (\cref{app:impl}). Each head then keeps its $b_{\ell,h}$ highest-scoring tokens under $s$.

\begin{algorithm}[t]
  \caption{\hapc{} (once per document, before any question)}
  \label{alg:hapc}
  \begin{algorithmic}
    \STATE {\bfseries Input:} context $C$, budget ratio $\rho$, base method (scores $p$, budgets $b^{\text{base}}$), probes $q_1,\dots,q_N$
    \STATE Prefill $C$ to obtain the full KV cache
    \FOR{$n=1$ {\bfseries to} $N$}
      \STATE $a^{(n)} \leftarrow$ attention of $q_n$ on $C$ (\cref{eq:probe-attn}); restore cache
    \ENDFOR
    \STATE $\bar a \leftarrow$ bias-corrected EMA of $a^{(1)},\dots,a^{(N)}$ \hfill (\cref{eq:ema})
    \STATE $s \leftarrow \alpha_N \tilde p + (1-\alpha_N)\bar a$ \hfill (\cref{eq:scores})
    \STATE $b \leftarrow$ blend of $b^{\text{base}}$ and $b^{\text{probe}}(\bar a)$ \hfill (\cref{eq:budgets})
    \STATE In each head $(\ell,h)$ keep the 4 sinks and the top-$(b_{\ell,h}-4)$ tokens by $s$
    \STATE {\bfseries Return:} compressed cache, reused for all questions
  \end{algorithmic}
\end{algorithm}

\subsection{Variants, Cost and Hyperparameters}
\begin{figure}[!htb]
  \centering
  \includegraphics[width=\linewidth,trim={14.2bp 130.3bp 5.3bp 55bp},clip]{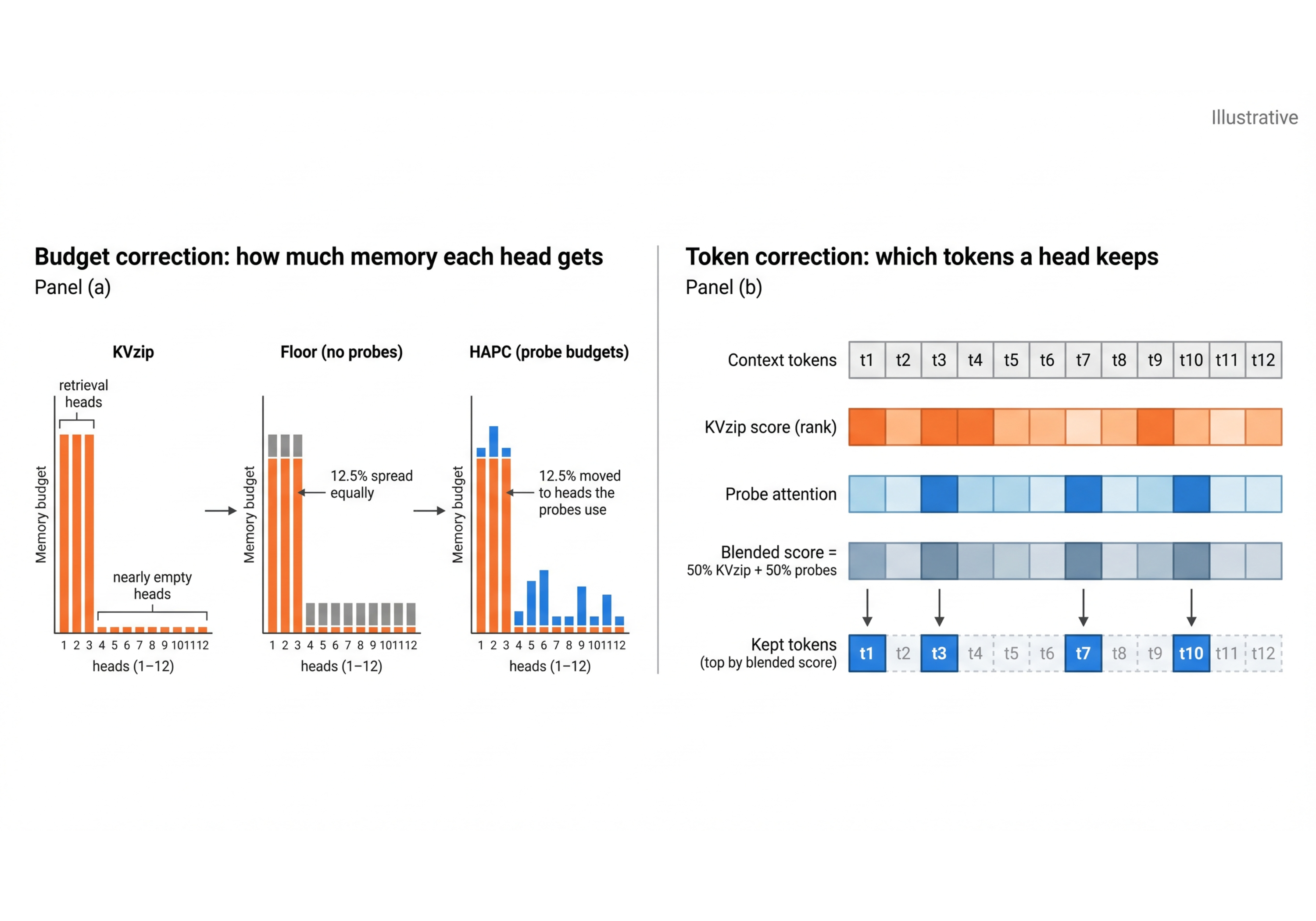}
  \caption{Schematic of \hapc{}'s two corrections (illustrative, not data). (a) \kvzip{} concentrates the budget on a few retrieval heads and leaves many heads nearly empty. The probe-free floor (\cref{eq:floor}) adds 12.5\% of an equal share to every head, while \hapc{}'s budget correction moves the same 12.5\% toward the heads the probes use (\cref{eq:budgets}). (b) Within one head, \kvzip{}'s rank scores and the probe attention are averaged with equal weight (\cref{eq:scores}), and the head keeps its highest-scoring tokens under the blended score. 
  }
  \label{fig:corrections}
\end{figure}

\paragraph{Variants.}
For the analysis in \cref{sec:analysis}, \emph{budgets only} uses $b$ from \cref{eq:budgets} with the base scores $p$, and \emph{tokens only} uses the base budgets $b^{\text{base}}$ with the corrected scores $s$. Full \hapc{} uses both. As a probe-free control, the \emph{floor} replaces the probes' split in \cref{eq:budgets} by an equal split,
\begin{equation}
  b^{\text{floor}}_{\ell,h} = \operatorname{round}\Big((1-\beta_N)\, b^{\text{base}}_{\ell,h} + \beta_N\, \frac{B}{LH}\Big),
  \label{eq:floor}
\end{equation}
which moves the same amount of memory as \hapc{} (12.5\% for five probes) but uses no probe: every head receives at least $\beta_N$ times its equal share, in the spirit of AdaKV's per-head safeguard \citep{feng2024adakv}. \emph{Floor + tokens} combines $b^{\text{floor}}$ with the corrected scores $s$. \Cref{fig:corrections} illustrates the two corrections and the floor.

\paragraph{Cost.}
\hapc{} adds $N$ forward passes of short probe segments over the cached context (no decoding) and a few vectorized operations on $L\times H\times T$ arrays. It runs once per document and is amortized over all questions about that document. \Cref{tab:cost} reports measured times.

\paragraph{Hyperparameters.}
$\lambda$, $n_0$, the rank transform and $\beta$ were selected once on tuning documents (10 NQ pages and 10 SQuAD articles, disjoint from evaluation) with Llama-3.2-3B, in preliminary experiments that used real past questions as the signal (\cref{app:robust}). They are kept fixed for all models and benchmarks, including RULER and the four models other than Llama-3.2-3B, for which no tuning was done.

\section{Experiments}
\label{sec:experiments}

\subsection{Setup}
\label{sec:setup}

\paragraph{Models.}
Llama-3.2-3B-Instruct, Llama-3.1-8B-Instruct \citep{grattafiori2024llama3}, Mistral-7B-Instruct-v0.3 \citep{jiang2023mistral}, Mistral-NeMo-Instruct-2407 (12B) \citep{mistral2024nemo} and Gemma-3-12B-it \citep{team2025gemma3}, in bfloat16 with greedy decoding (up to 16 new tokens for NQ and SQuAD; the per-task length for RULER). The \kvzip{} paper evaluates Llama-3.1 and Gemma-3 models \citep{kim2025kvzip}, and the \ea{} paper evaluates Llama-3.1-8B \citep{devoto2025expected}. We do not evaluate Qwen models, because they are not permitted on our compute cluster (HiPerGator at the University of Florida) under university policy.

\paragraph{Gemma-3.}
Gemma-3 uses five sliding-window layers, which attend only to the last 1,024 tokens, for every full-attention layer \citep{team2025gemma3}, so 8 of the 48 layers of the 12B model keep the whole context. As in the \kvzip{} authors' implementation for Gemma-3 (\url{https://github.com/snu-mllab/KVzip}) and in KVPress's other presses, we score and compress only the full-attention layers and leave the sliding-window layers unchanged; the budget ratio $\rho$ refers to the full-attention layers. KVPress's \kvzip{} does not support Gemma-3, so we extend it in this way; on the other four models, our \kvzip{} code path is the unchanged KVPress code, and a unit test checks that its scores are identical (\cref{app:impl}). \hapc{} and our reimplemented baselines also act only on the full-attention layers.

\paragraph{Benchmarks.}
\textbf{NQ.} We group Natural Questions \citep{kwiatkowski2019nq} by Wikipedia page and keep pages with at least 30 answerable short-answer questions, placing each question in the page text; 10 pages are used for tuning and 42 for evaluation (median 16.6K tokens, maximum 53.5K, Llama tokenizer). For Mistral-7B, whose context window is 32K tokens, we keep the 32 evaluation pages with at most 30K tokens. Each page is compressed once and then queried with 20 of its questions. \textbf{SQuAD.} SQuAD v1.1 articles \citep{rajpurkar2016squad} with 3K--12K words are used as documents (10 tuning, 50 evaluation; median 7.2K tokens), each queried with 60 questions. \textbf{RULER} \citep{hsieh2024ruler}: 20 examples from each of the 13 tasks at 4K and at 16K tokens (the test split used by the KVPress benchmark), one question per context, with each task's answer prefix. In all benchmarks the questions arrive after compression, so all methods are evaluated query-agnostically.

\paragraph{Evaluation.}
We score only \emph{context-dependent} questions: those the model answers incorrectly without the context and correctly with the full, uncompressed cache. Full-cache accuracy is therefore 100\% by construction, and each number measures how much of the model's own context-grounded ability survives compression. Because this question set depends on the model, numbers are comparable across methods for one model, but not across models. A prediction is correct if a gold answer appears in it after SQuAD-style normalization; for RULER we require \emph{all} gold strings (any, for the two QA tasks), which is stricter than RULER's partial-credit metric. Accuracy is averaged within each document, then across documents. Differences between methods are evaluated on the same questions with a paired bootstrap over documents (5,000 resamples; 95\% intervals) \citep{efron1994bootstrap}. Depending on the model, this leaves 28--42 NQ pages, 50 SQuAD articles and 179--237 RULER examples per setting (\cref{app:full}). \Cref{app:leak} adds a stricter control for answers recalled from parametric memory.

\paragraph{Baselines.}
All methods, including \kvzip{}, are run by us on the same models with the same budget, sinks and prompts, rather than copied from the original papers, using KVPress 0.5.5 (\url{https://github.com/NVIDIA/kvpress}) \citep{devoto2025expected}. For NQ and SQuAD on the first four models, the baselines without \hapc{} were run in separate jobs on the same documents and questions; \kvzip{}'s predictions are identical across these jobs (99.7\% of predictions for Llama-3.2-3B on SQuAD, 100\% elsewhere), so all rows of \cref{tab:main} are directly comparable. For Gemma-3-12B all methods come from one job. Query-agnostic: \kvzip{}, \ea{}, AdaKV-EA, CriticalKV-Ada, Compactor, KeyDiff, K-norm and, where public weights exist, KVzap (Llama-3.1-8B only) and DuoAttention (Llama-3.1-8B and Mistral-7B); Fast KVzip gates are not released for our models. Methods designed for the query-aware setting (SnapKV, TOVA) and StreamingLLM are run with the context alone (PyramidKV failed on many documents and is omitted), as they would be when the question arrives later. We reimplement three closely related methods (details in \cref{app:baselines}): \textbf{HeadKV}-R \citep{fu2025headkv}, with retrieval scores computed by needle-in-a-haystack copy tests on the NQ tuning pages and \kvzip{} token scores, reporting the best of three budget-pool sizes in every cell, which favors HeadKV; a \textbf{TaskPress}-style method that combines task-description attention with a value-magnitude proxy \citep{park2026taskpress}; and \textbf{Beyond RAG} zero-shot and few-shot \citep{corallo2025beyondrag}, where a task description and three generic QA examples select tokens. The main text shows the strongest and most closely related baselines; all methods at all budgets are in \cref{app:full}.

\begin{table}[t]
\centering
\caption{Accuracy (\%) on context-dependent questions at a 20\% KV budget (full cache = 100). Columns: NQ, SQuAD (SQ), RULER-4K (R4), RULER-16K (R16). ``w/o NeMo'' is the average over the 16 settings of the other four models. $^\dagger$Query-aware method run without the question. $^\ddagger$Reimplementation; HeadKV shows the best of three pool sizes per cell. Best per column in bold. All budgets, all baselines and significance marks: \cref{app:full}.}
\label{tab:main}
\setlength{\tabcolsep}{2.0pt}
\footnotesize
\resizebox{\linewidth}{!}{%
\begin{tabular}{l cccc cccc cccc cccc cccc cc}
\toprule
& \multicolumn{4}{c}{Llama-3.2-3B} & \multicolumn{4}{c}{Llama-3.1-8B} & \multicolumn{4}{c}{Mistral-7B} & \multicolumn{4}{c}{Mistral-NeMo-12B} & \multicolumn{4}{c}{Gemma-3-12B} & & \\
\cmidrule(lr){2-5}\cmidrule(lr){6-9}\cmidrule(lr){10-13}\cmidrule(lr){14-17}\cmidrule(lr){18-21}
Method & NQ & SQ & R4 & R16 & NQ & SQ & R4 & R16 & NQ & SQ & R4 & R16 & NQ & SQ & R4 & R16 & NQ & SQ & R4 & R16 & Avg & \makecell{w/o\\NeMo} \\
\midrule
\multicolumn{23}{l}{\textit{Query-agnostic compression}} \\
SnapKV$^\dagger$       & 44.0 & 22.3 & 19.1 & 24.5 & 48.5 & 27.1 & 22.8 & 29.7 & 55.3 & 28.4 & 17.4 & 19.0 & 56.5 & 30.0 & 19.8 & 20.9 & 48.9 & 25.6 & 32.6 & 29.7 & 31.1 & 30.9 \\
\ea{}                  & 65.5 & 36.3 & 21.9 & 29.9 & 63.9 & 41.3 & 29.7 & 25.6 & 71.2 & 41.2 & 13.4 & 13.4 & 62.1 & 38.5 & 18.1 &  6.3 & 43.6 & 39.1 & 15.3 & 17.4 & 34.7 & 35.5 \\
AdaKV-EA               & 72.7 & 38.4 & 26.0 & 31.0 & 69.5 & 45.7 & 37.5 & 28.8 & 79.4 & 50.9 & 20.5 & 16.8 & 53.7 & 43.3 & 24.1 &  9.4 & 40.8 & 34.7 & 14.4 & 22.6 & 38.0 & 39.4 \\
Compactor              & 72.6 & 50.9 & 61.9 & 69.6 & 72.5 & 61.0 & 66.8 & 74.0 & 72.5 & 55.1 & 54.5 & 55.9 & 51.9 & 55.8 & 68.4 & 61.3 & 64.2 & 51.3 & 68.6 & 62.1 & 62.5 & 63.3 \\
\kvzip{}               & 71.0 & 81.3 & 81.9 & 79.3 & \textbf{87.9} & 94.1 & \textbf{97.8} & 93.2 & 78.7 & 89.5 & \textbf{93.3} & 85.5 & 32.1 & 82.5 & \textbf{97.9} & 57.6 & 77.7 & \textbf{72.8} & 83.5 & 71.3 & 80.4 & 83.7 \\
\midrule
\multicolumn{23}{l}{\textit{Replacing a component with a task or head signal}} \\
TaskPress-style$^\ddagger$ & 68.8 & 32.6 & 54.4 & 51.6 & 71.8 & 38.4 & 41.4 & 61.2 & 72.3 & 35.5 & 31.7 & 28.5 & 70.5 & 37.3 & 30.4 & 34.0 & 74.4 & 56.6 & 55.1 & 55.4 & 50.1 & 51.9 \\
Beyond RAG (FS)$^\ddagger$ & 71.2 & 36.0 & 52.6 & 61.4 & 73.9 & 40.5 & 40.5 & 60.7 & 71.0 & 35.5 & 35.3 & 31.3 & 70.1 & 36.6 & 35.0 & 38.7 & 77.1 & 56.7 & 44.5 & 51.3 & 51.0 & 52.5 \\
HeadKV$^\ddagger$          & 81.0 & 79.1 & 85.1 & 87.5 & 81.7 & 89.3 & 88.4 & 90.4 & 89.3 & 84.4 & 84.4 & 78.2 & 57.8 & 82.0 & 92.8 & 70.2 & 78.5 & 67.8 & 79.7 & 73.3 & 81.0 & 82.4 \\
\midrule
\rowcolor{gray!15}
\kvzip{} + \hapc{} & \textbf{90.1} & \textbf{89.1} & \textbf{88.8} & \textbf{89.7} & 86.0 & \textbf{96.0} & \textbf{97.8} & \textbf{98.2} & \textbf{91.9} & \textbf{92.1} & 92.0 & \textbf{89.4} & \textbf{85.7} & \textbf{85.9} & 95.4 & \textbf{92.1} & \textbf{85.0} & 66.0 & \textbf{90.7} & \textbf{81.5} & \textbf{89.2} & \textbf{89.0} \\
\bottomrule
\end{tabular}}
\end{table}

\subsection{Main Results}
\begin{figure}[!htb]
  \centering
  \includegraphics[width=\linewidth]{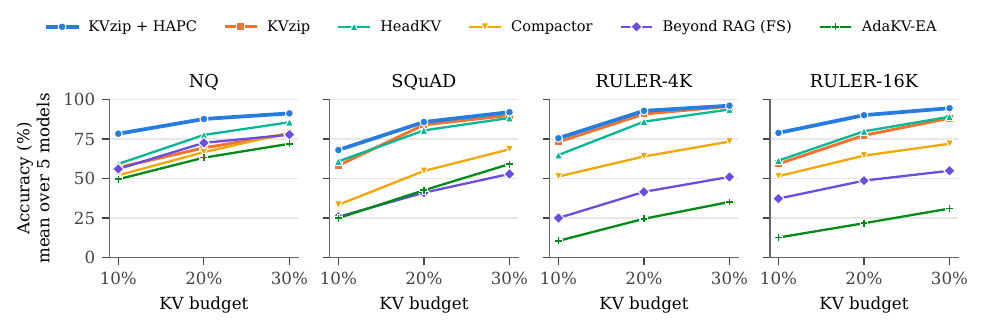}
  \caption{Accuracy on context-dependent questions as a function of the KV budget, averaged over the five models. \kvzip{} + \hapc{} is the highest curve at every budget on every benchmark, and its lead over \kvzip{} is largest at the smallest budget on NQ and RULER-16K. Per-model values: \cref{app:full}.}
  \label{fig:budget}
\end{figure}

\Cref{tab:main} reports accuracy at a 20\% budget, and \cref{fig:budget} shows the averages at all three budgets. Among existing query-agnostic methods, \kvzip{} is the strongest on average (80.4\%), consistent with \citet{kim2025kvzip}; methods based on expected attention, and query-aware methods run without the question, retain far less (31--38\% on average). \hapc{} applied to \kvzip{} raises the average to 89.2\% and is best or tied in 16 of the 20 model--benchmark pairs. Over all 60 settings (5 models $\times$ 4 benchmarks $\times$ 3 budgets), the difference to \kvzip{} is significantly positive in 37 and significantly negative in 2 (95\% paired bootstrap; \cref{app:full}), and 16 of the 20 pairs have a significant gain at one or more budgets. Without Mistral-NeMo, the average rises from 83.7\% to 89.0\%; without only its NQ setting, from 83.0\% to 89.4\%.

The four pairs where \hapc{} is not best are informative. For Llama-3.1-8B on NQ, \hapc{} is 1.9 points below \kvzip{} at 20\% and the differences at all budgets are not significant; we find no gain from either component of \hapc{} in this setting (\cref{tab:dec10,tab:dec20}). On RULER-4K with Mistral-7B and Mistral-NeMo, \kvzip{} already retains 93--98\% and \hapc{} is 1--3 points lower (significant only for Mistral-NeMo at 20\%, $-2.5$ [$-5.1$, $-0.4$]). For Gemma-3-12B on SQuAD, \hapc{} is 6.8 points lower at 20\% ([$-9.6$, $-3.9$]), although it is higher at 10\% ($+3.2$, significant) and equal at 30\% ($+0.3$). In this setting the budget correction alone helps ($+1.6$ at 20\%), while the token correction alone loses 7.2 points (\cref{tab:dec20}), and the loss stays when the number of probes changes with the weights held fixed ($-7.3$, $-6.5$, $-6.8$ and $-7.6$ points with 1, 3, 5 and 10 probes; \cref{app:robust}). This points to the token correction, whose weight $\alpha_N$ is the same for every model, as the cause; the loss remains on questions that cannot be answered from memory ($-7.3$; \cref{app:leak}).

On Gemma-3-12B, the model from a third family, \hapc{} improves \kvzip{} significantly on NQ (at 10\% and 30\%), RULER-4K (at 10\% and 20\%) and RULER-16K (at all budgets), with the largest gains at 10\% (\cref{app:full}).

\subsection{A Closer Look at Mistral-NeMo on NQ}
\label{sec:nemo}
The largest gain occurs where \cref{sec:split-analysis} found \kvzip{}'s split to fail: Mistral-NeMo on NQ, from 32.1\% to 85.7\% ($+53.7$ [$+39.6$, $+67.3$]). Because a gain of this size invites suspicion, we checked it in six ways (details in \cref{app:nemo}).
(i) \emph{The low \kvzip{} number is not caused by our code.} Running \kvzip{}'s own scores and budgets through \hapc{}'s masking code with zero probes gives 33.6\%, close to the KVPress implementation (32.1\%). Mistral-NeMo has no sliding-window layers and a head dimension (128) that differs from hidden size divided by heads (160); we checked that the KVPress \kvzip{} code uses the model's own head dimension and attention scale.
(ii) \emph{32.1\% is low for this model, not 85.7\% high.} On the same pages and questions, \ea{} retains 62.1\%, Beyond RAG 70.1\%, the TaskPress-style method 70.5\%, and \kvzip{}'s scores with equal budgets 70.8\%.
(iii) \emph{The gain is broad.} \hapc{} is better on 28 of the 38 pages, equal on 7 and worse on 3, and better on 19 of the 20 pages longer than 16K tokens.
(iv) \emph{It reproduces, also with the authors' code.} Two reruns give identical predictions for every method, budget and probe count (\cref{app:robust}), and the same pattern appears on RULER-16K, a different benchmark (57.6\% to 92.1\%). The \kvzip{} authors' implementation, which we ported to Mistral models without changing its algorithm, fails in the same way: 37.8\% at 20\% and 14.4\% on pages longer than 16K tokens, while it agrees with KVPress on Llama-3.1-8B, a model it supports (88.4\% vs.\ 87.9\%; \cref{app:nemo}).
(v) \emph{It is not recall from memory.} On questions that remain unanswerable when the answer is hidden from the cache, \kvzip{} retains 32.3\% and \hapc{} 81.1\%.
(vi) \emph{The failure is visible in the outputs.} At 20\%, \kvzip{} returns an empty answer for 13.4\% of the questions (17.6\% with the authors' code) and \hapc{} for none.
Mistral-NeMo's full-cache accuracy on NQ is lower than Mistral-7B's (50.1\% vs.\ 56.4\% of all questions) but higher on SQuAD and both RULER lengths (\cref{app:nemo}). Its low \kvzip{} number on NQ is therefore a property of the compression, not of a weaker model: on the same questions, other methods retain 62--71\%. We do not know why \kvzip{}'s split fails on long Mistral-NeMo pages, but the failure is not specific to one implementation. The averages without this model are reported with \cref{tab:main}.

\subsection{Gains Grow with Context Length}
\begin{figure}[t]
  \centering
  \includegraphics[width=\linewidth]{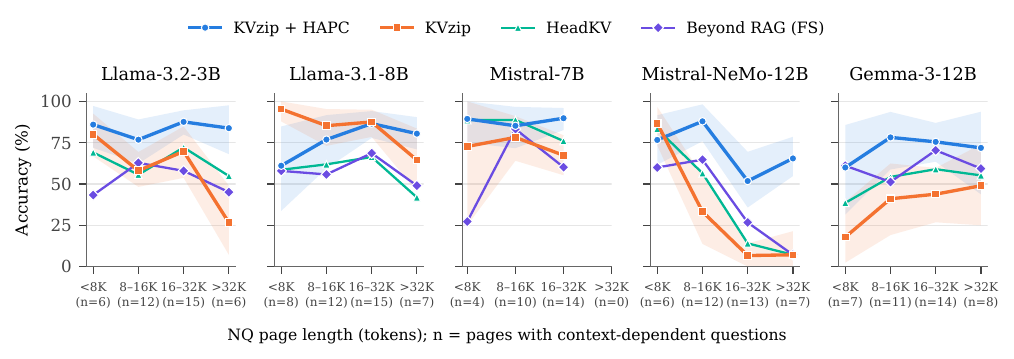}
  \caption{Accuracy at a 10\% budget by NQ page length; $n$ is the number of pages with context-dependent questions in each bucket (Mistral-7B uses pages of at most 30K tokens; lengths use each model's tokenizer). Shaded bands are 95\% bootstrap intervals over pages for \kvzip{} and \kvzip{} + \hapc{}. HeadKV uses, for each model, the pool size that is best on NQ at this budget. The gains of \hapc{} concentrate on long pages for most models; on short pages it can lose accuracy. Buckets are small, so intervals are wide.}
  \label{fig:length}
\end{figure}

RULER lets us change the context length while keeping the tasks fixed. \Cref{tab:ruler} shows that, for every model and at both budgets, \hapc{}'s gain over \kvzip{} is larger at 16K tokens than at 4K tokens; at 4K it is small, absent or negative except for Llama-3.2-3B at 20\% and Gemma-3-12B. On NQ, where page lengths vary naturally, gains concentrate on pages longer than 8K tokens for most models (\cref{fig:length}). On pages shorter than 8K tokens, \hapc{} lowers accuracy for Llama-3.1-8B (95\% to 61\% at a 10\% budget) and Mistral-NeMo, although these buckets contain only 6--8 pages; for Gemma-3-12B it raises accuracy at every length.

\begin{table}[t]
\centering
\caption{Gain of \kvzip{} + \hapc{} over \kvzip{} (points) on the same 13 RULER tasks at two context lengths, with 95\% paired bootstrap intervals. Bold: the interval excludes zero.}
\label{tab:ruler}
\small
\begin{tabular}{l cc cc}
\toprule
& \multicolumn{2}{c}{10\% budget} & \multicolumn{2}{c}{20\% budget} \\
\cmidrule(lr){2-3}\cmidrule(lr){4-5}
Model & 4K & 16K & 4K & 16K \\
\midrule
Llama-3.2-3B     & $+4.7$ {\scriptsize[$-0.5$, $+9.8$]} & $\mathbf{+22.3}$ {\scriptsize[$+15.8$, $+28.8$]} & $\mathbf{+7.0}$ {\scriptsize[$+3.3$, $+11.2$]} & $\mathbf{+10.3}$ {\scriptsize[$+6.0$, $+15.2$]} \\
Llama-3.1-8B     & $+2.6$ {\scriptsize[$-0.9$, $+6.0$]} & $\mathbf{+5.5}$ {\scriptsize[$+1.8$, $+9.6$]} & $0.0$ {\scriptsize[$-1.7$, $+1.7$]} & $\mathbf{+5.0}$ {\scriptsize[$+2.3$, $+8.2$]} \\
Mistral-7B       & $-3.1$ {\scriptsize[$-8.0$, $+1.8$]} & $\mathbf{+8.4}$ {\scriptsize[$+2.2$, $+14.5$]} & $-1.3$ {\scriptsize[$-3.6$, $+0.4$]} & $+3.9$ {\scriptsize[$-0.6$, $+8.4$]} \\
Mistral-NeMo-12B & $+1.3$ {\scriptsize[$-2.5$, $+5.1$]} & $\mathbf{+41.9}$ {\scriptsize[$+34.6$, $+49.2$]} & $\mathbf{-2.5}$ {\scriptsize[$-5.1$, $-0.4$]} & $\mathbf{+34.6}$ {\scriptsize[$+27.7$, $+41.4$]} \\
Gemma-3-12B      & $\mathbf{+6.4}$ {\scriptsize[$+0.4$, $+12.3$]} & $\mathbf{+20.0}$ {\scriptsize[$+12.8$, $+27.7$]} & $\mathbf{+7.2}$ {\scriptsize[$+2.5$, $+11.9$]} & $\mathbf{+10.3}$ {\scriptsize[$+4.6$, $+16.4$]} \\
\bottomrule
\end{tabular}
\end{table}

\subsection{Generality: A Second Base Method}
To test whether \hapc{} is specific to \kvzip{}, we apply it unchanged to AdaKV-EA. \Cref{tab:adakv} shows that \hapc{} improves this base in 15 of 20 model--benchmark pairs (significant at one or more budgets; \cref{tab:full-adakv}), including all four benchmarks on Gemma-3-12B, with the largest gains on NQ and RULER-16K; it lowers accuracy significantly only on SQuAD with Mistral-7B ($-4.2$ and $-3.9$ points at 20\% and 30\%). The resulting system remains far below \kvzip{}-based compression, because the base's token scores are much weaker (e.g., 45.1\% vs.\ 79.3\% on RULER-16K with Llama-3.2-3B); the purpose of this experiment is generality, not a better combination.

\begin{table}[t]
\centering
\caption{\hapc{} on a second base method: accuracy (\%) at a 20\% budget, AdaKV-EA $\to$ AdaKV-EA + \hapc{}. Bold: the 95\% interval of the difference excludes zero.}
\label{tab:adakv}
\small
\begin{tabular}{l cccc}
\toprule
Model & NQ & SQuAD & RULER-4K & RULER-16K \\
\midrule
Llama-3.2-3B     & \textbf{71.0 $\to$ 77.6} & 38.3 $\to$ 38.8 & 24.7 $\to$ 29.3 & \textbf{31.5 $\to$ 45.1} \\
Llama-3.1-8B     & 68.8 $\to$ 68.6 & 45.7 $\to$ 45.6 & 37.9 $\to$ 35.3 & \textbf{29.7 $\to$ 40.6} \\
Mistral-7B       & 79.8 $\to$ 82.3 & \textbf{50.7 $\to$ 46.5} & 20.1 $\to$ 22.8 & \textbf{15.6 $\to$ 25.1} \\
Mistral-NeMo-12B & \textbf{54.4 $\to$ 79.0} & 42.7 $\to$ 44.9 & 24.1 $\to$ 24.5 & \textbf{9.4 $\to$ 16.8} \\
Gemma-3-12B      & \textbf{40.2 $\to$ 71.5} & \textbf{34.6 $\to$ 40.1} & \textbf{14.4 $\to$ 24.6} & \textbf{23.1 $\to$ 33.8} \\
\midrule
Average          & \multicolumn{4}{c}{37.8 $\to$ 44.6} \\
\bottomrule
\end{tabular}
\end{table}

\subsection{Efficiency}
\label{sec:efficiency}
\Cref{tab:cost} reports per-document costs on NQ. Running five probes takes 0.30--0.65\,s, 6--10\% of the time spent on prefilling and \kvzip{} scoring; across all 20 model--benchmark runs the median is 10\% (range 6--20\%, the maximum on short RULER-4K contexts). The cost is paid once per document. All times were measured on one NVIDIA B200 GPU, so absolute times will be longer on smaller GPUs; we therefore report the overhead relative to prefill and \kvzip{} scoring measured on the same GPU. The method needs no special hardware: per document it keeps one $L\times H\times T$ array of probe attention, the same shape as \kvzip{}'s score array (23\,MB in 32-bit precision for Mistral-NeMo on a median NQ page). Like the KVPress implementations of \kvzip{} and AdaKV, our implementation realizes non-uniform head budgets by masking evicted entries; the memory column is therefore an estimate from the number of kept entries, not a measurement, and realizing it physically requires a kernel that supports variable per-head lengths.

\begin{table}[t]
\centering
\caption{Per-document cost on NQ (medians over pages, one NVIDIA B200 GPU) and KV memory in 16-bit precision, estimated from the number of kept entries (not measured). Probe time is for $N=5$ probes; overhead is relative to prefill plus \kvzip{} scoring. $^\ast$For Gemma-3-12B, memory is that of its hybrid cache: the eight full-attention layers (compressed) plus 1,024-token windows in the 40 sliding-window layers (0.34\,GB, not compressed).}
\label{tab:cost}
\small
\begin{tabular}{l c ccc c cc}
\toprule
& & \multicolumn{3}{c}{Time (s)} & & \multicolumn{2}{c}{Est.\ KV memory (GB)} \\
\cmidrule(lr){3-5}\cmidrule(lr){7-8}
Model & Tokens & Prefill & \kvzip{} & Probes & Overhead & Full & 20\% \\
\midrule
Llama-3.2-3B     & 16.6K & 0.38 & 2.63 & 0.30 & 10\% & 1.91 & 0.38 \\
Llama-3.1-8B     & 16.6K & 0.62 & 3.63 & 0.37 &  9\% & 2.18 & 0.44 \\
Mistral-7B       & 15.9K & 0.57 & 2.97 & 0.36 & 10\% & 2.09 & 0.42 \\
Mistral-NeMo-12B & 18.3K & 0.90 & 5.40 & 0.50 &  8\% & 2.99 & 0.60 \\
Gemma-3-12B      & 18.1K & 2.22 & 7.95 & 0.65 &  6\% & 1.52$^\ast$ & 0.57$^\ast$ \\
\bottomrule
\end{tabular}
\end{table}

\section{Analysis}
\label{sec:analysis}

\subsection{What Do the Probes Correct? A Probe-Free Floor Control}
\label{sec:floor}
\begin{figure}[!htb]
  \centering
  \includegraphics[width=\linewidth]{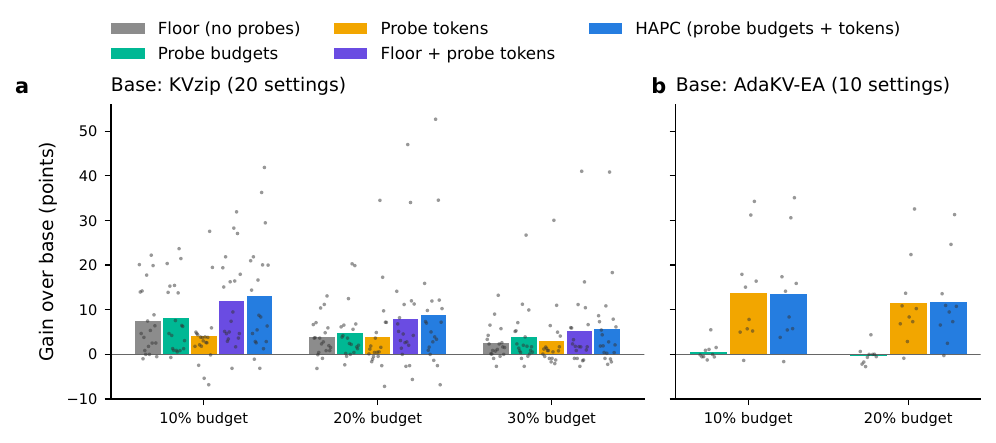}
  \caption{What do the probes correct? (a) Gain over \kvzip{} (points) in 20 settings (5 models $\times$ 4 benchmarks): a probe-free floor (12.5\% of every head's budget from an equal split), the probes' budget correction, their token correction, the floor with the token correction, and \hapc{}. The floor recovers most of the budget correction's gain, and the token correction adds most of the rest. (b) For AdaKV-EA (5 models $\times$ \{NQ, RULER-16K\}), only the token correction helps. Bars: means; dots: individual settings. Values: \cref{tab:floor} and \cref{app:decomp}.}
  \label{fig:decomp}
\end{figure}

The budget correction moves 12.5\% of the memory, and much of it lands in heads that \kvzip{} leaves almost empty (\cref{fig:budgets}). Do the probes matter for the budgets, or would any minimum per head do? We compare five variants with \kvzip{} on the same documents and questions, in all 20 model--benchmark settings and at three budgets (\cref{fig:decomp}, \cref{tab:floor}; per setting in \cref{app:decomp}): the floor of \cref{eq:floor} (no probes), probe budgets, probe tokens, floor + probe tokens, and \hapc{}. These runs use 15 of the 20 NQ questions per page (55 of 60 on SQuAD) of \cref{tab:main}, so their \kvzip{} numbers differ slightly from it; every comparison is paired within one run.

\begin{table}[H]
\centering
\caption{Probe-free floor control, \kvzip{} base, 20 settings (5 models $\times$ 4 benchmarks). Top: \kvzip{}'s accuracy (\%) and each variant's mean gain over it (points). Bottom: paired differences, mean over the 20 settings with a 95\% interval from resampling documents within each setting, and the number of settings with a significant gain / loss.}
\label{tab:floor}
\small
\resizebox{\linewidth}{!}{%
\begin{tabular}{l ccc}
\toprule
& 10\% & 20\% & 30\% \\
\midrule
\kvzip{} (accuracy) & 61.7 & 80.3 & 87.7 \\
Floor, no probes & $+7.5$ & $+3.8$ & $+2.6$ \\
Probe budgets & $+8.1$ & $+4.9$ & $+3.9$ \\
Probe tokens & $+4.1$ & $+3.9$ & $+2.9$ \\
Floor + probe tokens & $+12.0$ & $+8.0$ & $+5.2$ \\
\hapc{} (probe budgets + probe tokens) & $+13.0$ & $+8.8$ & $+5.7$ \\
\midrule
Probe budgets $-$ floor & {\scriptsize $+0.5$ [$-0.2$, $+1.2$]; 2/0} & {\scriptsize $+1.0$ [$+0.4$, $+1.6$]; 2/0} & {\scriptsize $+1.3$ [$+0.5$, $+2.1$]; 8/1} \\
\hapc{} $-$ (floor + probe tokens) & {\scriptsize $+1.1$ [$+0.3$, $+1.8$]; 3/1} & {\scriptsize $+0.8$ [$+0.3$, $+1.4$]; 2/0} & {\scriptsize $+0.5$ [$0.0$, $+1.0$]; 4/1} \\
(Floor + probe tokens) $-$ floor & {\scriptsize $+4.4$ [$+3.1$, $+5.8$]; 7/2} & {\scriptsize $+4.1$ [$+2.9$, $+5.4$]; 7/2} & {\scriptsize $+2.7$ [$+1.7$, $+3.6$]; 6/2} \\
\bottomrule
\end{tabular}}
\end{table}

Three findings stand out. First, a floor recovers most of the budget correction: it gains $+7.5$, $+3.8$ and $+2.6$ points at 10, 20 and 30\%, against $+8.1$, $+4.9$ and $+3.9$ for the probes' budgets, which beat the floor significantly in only 2, 2 and 8 of the 20 settings. A floor of 12.5\% or 25\% of the equal share works about equally well, a 5\% floor less well, and equal budgets for every head lose 18.5--29.2 points (\cref{tab:floor-share}). Second, the probes' main contribution is the token correction: on top of the floor it adds $+4.4$, $+4.1$ and $+2.7$ points, and floor + probe tokens comes within about one point of \hapc{}. Third, probe-guided budgets add most where \kvzip{}'s split fails: on Mistral-NeMo at 20\% they beat the floor by 9.1 points on NQ and 6.8 on RULER-16K, against $-0.9$ to $+2.1$ points in every other setting at that budget (\cref{tab:dec20}).

For AdaKV-EA, from separate decomposition runs on NQ and RULER-16K (\cref{tab:dec-adakv}), correcting the budgets alone has no effect ($+0.6$ and $-0.3$ points on average at 10\% and 20\%), while correcting the token scores alone recovers essentially all of \hapc{}'s gain ($+13.7$ vs.\ $+13.5$ at 10\%). AdaKV already guarantees every head a minimum share, so it has no empty heads to lift, and \ea{}'s token scores are weak (6--38\% on RULER in \cref{tab:main}).

We read this as follows. \kvzip{}'s main budget error is that it starves many heads, and a small floor fixes most of it; the probes then help mainly by choosing which tokens fill each head, and their budget signal matters most where the base split fails badly. A simpler variant, floor + probe tokens, is therefore nearly as accurate as \hapc{} on average; we keep the probe budgets in \hapc{} because they help substantially on Mistral-NeMo and add about one point elsewhere at no extra cost, as the probes are computed anyway.

\subsection{Where Does the Corrected Budget Go?}
\begin{figure}[t]
  \centering
  \includegraphics[width=\linewidth]{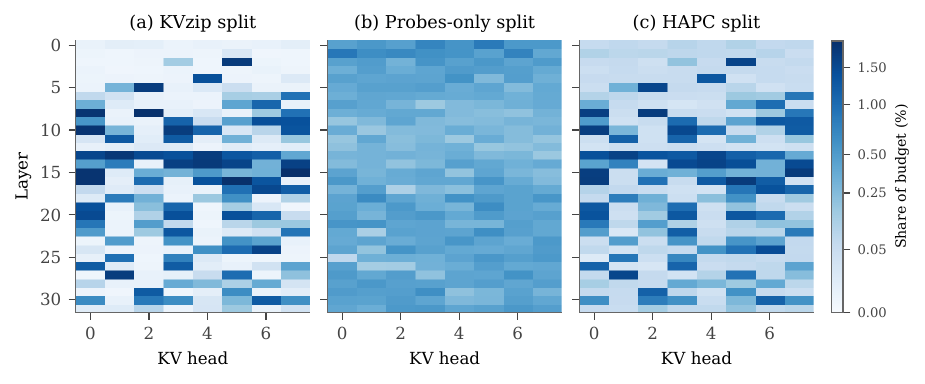}
  \caption{Per-head budget shares at a 20\% budget for one NQ page (``List of Super Bowl halftime shows'') with Llama-3.1-8B (32 layers $\times$ 8 KV heads): (a) \kvzip{}, (b) the split implied by the probes alone, and (c) \hapc{}, which blends 87.5\% of (a) with 12.5\% of (b) (before rounding). The difference between (a) and (c) is small by design: \kvzip{} leaves 137 of the 256 heads almost empty (white in (a), a median of 14 tokens each), and \hapc{} gives them a small share (light blue in (c), a median of 315 tokens each). The color scale is stretched at low values so that small budgets are visible.}
  \label{fig:budgets}
\end{figure}

\Cref{fig:budgets} shows the three splits for one page, and \cref{fig:heads} compares \kvzip{}'s budget shares with the shares implied by the probes alone across models. The probes spread memory much more evenly across heads: the 10\% of heads with the highest retrieval scores would receive only 7--13\% of the budget under the probe shares, against 22--58\% under \kvzip{}, and the rank correlation between probe shares and retrieval scores ranges from $-0.40$ to $0.37$. Because \hapc{} keeps 87.5\% of \kvzip{}'s split, the result moves a small share of memory from copying heads toward heads that the probes use, without giving up the split that \cref{tab:uniform} shows is usually valuable. \Cref{sec:floor} shows that most of the benefit comes from lifting the nearly empty heads rather than from where exactly the probes send the memory.

\subsection{Correcting versus Replacing}
Three baselines replace a component of a strong method. HeadKV replaces \kvzip{}'s split by budgets derived from retrieval scores; even with the best pool size chosen per cell, it reaches 81.0\% on average, close to \kvzip{} (80.4\%) and well below \kvzip{} + \hapc{} (89.2\%), and it improves on \kvzip{} mainly on NQ and RULER-16K (8 of 20 pairs at 20\%; \cref{tab:main}). Replacing the split by equal budgets lowers accuracy in 9 of 10 pairs at 20\% (\cref{tab:uniform}). Beyond RAG and the TaskPress-style method replace the token scores by surrogate-query attention under equal budgets; they average 50--51\%, although they do outperform \kvzip{} where \kvzip{}'s split fails (Mistral-NeMo, NQ). In contrast, \hapc{} keeps 87.5\% of \kvzip{}'s budget split and half of the weight on its scores, and changes only what the probes indicate. The probe-free floor of \cref{sec:floor} is also a correction rather than a replacement, and it recovers most of the budget gain.

\subsection{Robustness and Controls}
\paragraph{Number and kind of probes.} With the mixing weights held fixed ($\alpha=0.5$, $\beta_N=0.125$), the number of probes matters little beyond three. Averaged over 5 models $\times$ \{NQ, SQuAD\} and three budgets, one probe is 1.3 points below five ([$-1.8$, $-0.7$]), three probes are within 0.3 points of five, and ten probes are not better than five ($-0.3$ [$-0.7$, $+0.1$]; \cref{tab:fixedw}). A reworded probe set and questions written by the model itself give gains similar to the generic set, and a single task description gives smaller gains (Llama-3.2-3B; \cref{app:robust}). The gains are reproduced on a second draw of evaluation questions from the same NQ pages.
\paragraph{Parametric memory.} Context-dependent questions may still be answered partly from memory once the page reminds the model of the topic. We hide the gold evidence and every occurrence of the answer string from the full cache; questions still answered correctly (19--34\% on NQ, 5--10\% on SQuAD) are removed. On the remaining questions, the differences between \hapc{} and \kvzip{} change by at most 5 points and keep their sign for all five models (\cref{app:leak}), so they are not explained by recall from memory.
\paragraph{Run-to-run variation.} Two reruns of Mistral-NeMo on NQ match the final run's predictions on every question for every method, budget and probe count, and the floor-control runs reproduce the final runs' \kvzip{}, \hapc{} and budgets-only predictions on all shared questions for every model except Llama-3.2-3B, whose set of context-dependent questions differs by about 2\% between runs (\cref{app:robust}). One earlier run of Mistral-NeMo on NQ gave lower \hapc{} accuracy (61.1\% vs.\ 69.7\% at 10\%) with identical \kvzip{} results; we traced it to a bug in that run, in which the parametric-memory control left a key mask on the attention layers while the probes were measured, and the fixed code reproduces the final run exactly. All comparisons are paired within a run.

\section{Related Work}
\label{sec:related}

\paragraph{Query-aware KV cache eviction.}
Attention-based eviction keeps the entries that received the most attention, either accumulated over decoding \citep{zhang2023h2o,oren2024tova} or measured from an observation window at the end of the prompt \citep{li2024snapkv}, possibly with layer-dependent budgets \citep{cai2024pyramidkv}. StreamingLLM keeps attention sinks and a recent window \citep{xiao2024streamingllm}; other scores use key norms \citep{devoto2024l2norm} or key diversity \citep{park2025keydiff}. Lookahead Q-Cache generates pseudo responses to obtain better observation queries \citep{wang2025laq}, but still conditions on the prompt that contains the question. We use several of these methods as baselines in the query-agnostic setting, where the question is absent at compression time.

\paragraph{Head-level budget allocation.}
AdaKV allocates a layer's budget across heads by letting all heads' entries compete, with a per-head safeguard that guarantees each head a minimum share \citep{feng2024adakv}; CriticalKV refines the selection criterion from an output-perturbation perspective \citep{feng2026criticalkv}. HeadKV assigns budgets from offline head-importance scores based on retrieval and reasoning \citep{fu2025headkv}, building on retrieval heads \citep{wu2024retrieval}; DuoAttention identifies retrieval and streaming heads by optimization \citep{xiao2025duoattention}. \kvzip{} also uses non-uniform head budgets by ranking all entries of the cache together \citep{kim2025kvzip}. Unlike these methods, \hapc{} does not define head importance from scratch; it corrects the budgets of an existing method with a per-document signal.

\paragraph{Query-agnostic and task-guided compression.}
\kvzip{} scores entries by context reconstruction \citep{kim2025kvzip}, \ea{} estimates future attention in closed form \citep{devoto2025expected}, Compactor uses leverage scores \citep{chari2025compactor}, KVzap is a fast, input-adaptive approximation of \kvzip{} \citep{jegou2026kvzap}, Fast KVzip trains lightweight gating modules with a reconstruction objective \citep{kim2026fastkvzip}, and KV$^2$ reprocesses only a proxy-selected subset of the context to compute eviction scores \citep{wesch2026kv2selfrefiningkvcache}. Offline compaction methods optimize a cache that is reused for many questions about a fixed context with the help of calibration data \citep{wagner2026kvsurgeoncompensationawareofflinekvcache}. Closest to our use of probes, Beyond RAG \citep{corallo2025beyondrag} replaces the query of a query-aware compressor by a task description and optional few-shot examples, building on \citet{corallo2024finch}, and TaskPress uses a task description to guide pruning \citep{park2026taskpress}. These methods use the surrogate query to \emph{select tokens}. \hapc{} instead uses generic probes to \emph{correct} a strong base method, and we show that the useful correction depends on the base method and the model.

\section{Limitations}
\label{sec:limits}
We evaluate models up to 12B parameters from three families, so behavior at larger scale is untested. Hyperparameters were tuned once on Llama-3.2-3B and kept fixed; in particular, the token blend $\alpha_N=0.5$ is the same for every model, and it is the likely cause of the loss for Gemma-3-12B on SQuAD (\cref{sec:experiments}); choosing it per model or per document is future work. The budget half of \hapc{} adds little beyond a simple floor except on Mistral-NeMo (\cref{sec:floor}), and our floor control takes one simple form; other ways to guarantee a minimum per head might do better. HeadKV, TaskPress and Beyond RAG are our reimplementations; we document them in \cref{app:baselines} and choose settings in HeadKV's favor, but original implementations could differ. For Gemma-3, KVPress has no \kvzip{} implementation, and we use our extension, which follows the authors' code (\cref{sec:setup}); for Mistral-NeMo, we ported the authors' code to Mistral models ourselves (\cref{app:nemo}). Why \kvzip{} fails on long Mistral-NeMo pages remains unexplained. NQ uses 28--42 pages per model, so per-setting intervals are wide. Answers to NQ and SQuAD are limited to 16 new tokens for all methods, including the full-cache run that defines the question set. \hapc{} adds to \kvzip{}'s scoring cost rather than removing it, our times come from a single B200 GPU, and memory savings are estimated from the number of kept entries; realizing them for non-uniform head budgets requires suitable kernels. Finally, \hapc{} does not help when the base method is already near the full-cache accuracy (RULER-4K for two models) or, for reasons we do not yet understand, for Llama-3.1-8B on NQ.

\section{Conclusion}
\label{sec:conclusion}
Query-agnostic KV cache compression must guess which entries future questions will need. We showed that the strongest current method in our experiments, \kvzip{}, owes much of its accuracy to an uneven per-head budget split that follows its copying objective, concentrates on retrieval heads and leaves many heads almost empty. Five generic probe questions, asked once per document, correct this split and the token scores at the same memory, raising mean accuracy at a 20\% budget from 80.4\% to 89.2\% across five models and four benchmarks (83.7\% to 89.0\% without Mistral-NeMo), with the largest gains on long contexts. A probe-free control shows that a small minimum per head recovers most of the budget correction's gain and that the probes' main value is the token correction, with probe-guided budgets mattering most where \kvzip{}'s split fails. For AdaKV with \ea{}, only the token correction helps. Choosing the strength of each correction per model or document, better ways to guarantee each head a minimum, and extending the analysis to larger models and other base methods are natural next steps.

\section*{Code and Data}
Code, result files and scripts to regenerate every table are available at \url{https://github.com/lili1501/hapc-reserach.git}. 

\bibliography{references}
\bibliographystyle{unsrtnat-keepcase}

\newpage
\appendix
\sloppy

\section{Probe Questions}
\label{app:probes}
The main method uses the first five questions of the generic set, in this order: (1) ``What is this document mainly about?'' (2) ``Who is the main person or group described?'' (3) ``When did the main event happen?'' (4) ``Where did it take place?'' (5) ``How many are there?'' The $N{=}10$ variant adds: ``What is it called?'', ``Who created, founded or started it?'', ``Why is it important?'', ``What happened first?'', ``Which one is the largest or most important?'' Each probe is formatted as ``Question: \ldots\textbackslash nAnswer with a short phrase only.'' after the context, with the model's chat template. The reworded set, the task description and the self-written probes used in \cref{app:robust} are listed in the released code.

\section{Implementation Details}
\label{app:impl}
\paragraph{Prompts.} The context is preceded by ``Read the following document and answer questions about it.'' and wrapped in the model's chat template; questions use the probe format above. Closed-book answers use the same question with an empty context.
\paragraph{Rounding of budgets.} \Cref{eq:budgets} is rounded by finding a scale $\gamma$ such that $\sum_{\ell,h}\operatorname{clip}(\gamma x_{\ell,h}, 4, T) = B$ by bisection, flooring, and assigning the remainder to the largest fractional parts. The total number of kept entries therefore equals that of the base method exactly.
\paragraph{Masking.} Non-uniform budgets are applied as a per-head boolean mask on the KV cache (KVPress attention masking), identical in mechanism to the KVPress implementations of \kvzip{} and AdaKV.
\paragraph{Gemma-3.} KVPress 0.5.5 raises an error when its \kvzip{} press is used with Gemma-3. Our extension subclasses that press and changes only what Gemma-3 requires: the scoring hooks are attached to the full-attention layers (every sixth layer), budgets are ranked over these layers only, the attention scale is read from each layer, and after each reconstruction chunk the sliding-window layers are returned to their state before the chunk. The \kvzip{} authors' code does the same for Gemma-3: it scores and prunes only the full-attention (``static'') layers and backs up and restores the sliding-window cache around each chunk (class \texttt{RetainHybridCache} in \texttt{attention/kvcache.py} of \url{https://github.com/snu-mllab/KVzip}, commit \texttt{5d84729}); KVPress's base press likewise skips sliding-window layers of Gemma-3. On Llama and Mistral models our subclass runs the unchanged KVPress code. Unit tests check that (i) on Llama its scores are identical to KVPress's \kvzip{} press; (ii) on Gemma-3 only full-attention layers are scored; (iii) \kvzip{} and our masking code give the same result when given \kvzip{}'s budgets; and (iv) our probe attention matches the model's eager attention.
\paragraph{Software and hardware.} KVPress 0.5.5, Transformers 5.2.0, PyTorch 2.8.0 with CUDA 12.8, PyTorch SDPA attention, one NVIDIA B200 GPU per run.

\section{Baseline Reimplementations}
\label{app:baselines}
\paragraph{HeadKV-R.} Retrieval scores: on the 10 NQ tuning pages we build fillers of 4K, 8K and 16K tokens, insert the sentence ``The special magic code for $\langle$word$\rangle$ is $\langle$7 digits$\rangle$.'' at depths 0.1--0.9 (four needles per length and depth; 60 trials), and ask the model to repeat it. While the needle is teacher-forced, a query head scores a hit when its maximum attention over the context falls on a needle token equal to the token being produced; scores are averaged over steps and trials and over the query heads of each KV group. For Gemma-3-12B only the heads of full-attention layers are scored. The models retrieved the code in 78\% (Llama-3.2-3B), 92\% (Gemma-3-12B) and 97--100\% (others) of the trials. Budgets follow HeadKV: a share $1-\pi$ of the total is split equally and a share $\pi$ is distributed in proportion to the normalized scores; tokens are selected by \kvzip{} scores. We report the best of $\pi \in \{0.2, 0.5, 0.8\}$ in every cell. Our hook-based copy scores match scores computed from eager attention exactly in unit tests.
\paragraph{TaskPress-style.} The paper describes guiding pruning with a task description and an outlier signal derived from quantization scale factors \citep{park2026taskpress}. We use the attention of the task description ``Answer short factual questions about this document: who, what, when, where, which, and how many.'' multiplied by each token's maximum absolute value-vector entry (a proxy for the per-token quantization scale), with equal budgets per head. This is an approximation of the published method.
\paragraph{Beyond RAG.} Following \citet{corallo2025beyondrag}, a task description (``Answer factual questions about this document.'') without (ZS) or with (FS) three generic QA examples is placed after the context, and its attention selects the top tokens of each head (equal budgets, a single chunk per document). The original few-shot examples are drawn from the evaluation data; we use generic examples to stay query-agnostic.

\section{Full Results}
\label{app:full}
All numbers below are recomputed from the result files with the evaluation protocol of \cref{sec:setup}. For NQ and SQuAD on the first four models, the baselines without \hapc{} come from separate jobs on the same documents and questions (\cref{sec:setup}). The number of context-dependent questions per setting is: NQ 186--269 questions on 28--42 pages; SQuAD 1,567--1,843 questions on 50 articles; RULER-4K 215--237 and RULER-16K 179--219 examples. KVzap has public weights only for Llama-3.1-8B, and DuoAttention only for Llama-3.1-8B and Mistral-7B. DuoAttention sets its own compression ratio (it removed a median of 86\%, 77\% and 67\% of the cache for target keep ratios of 10\%, 20\% and 30\%; 55--89\% across documents), so its numbers are not at exactly the same memory. PyramidKV failed on many documents in KVPress and is omitted. Several cheaper baselines were not run on NQ and SQuAD for Gemma-3-12B (``--''). The AdaKV-EA row uses the KVPress implementation; \cref{tab:full-adakv} uses our rebuild, which matches it to within 1.7 points.

\input{full_results}

\section{Decomposition and Floor Control per Setting}
\label{app:decomp}
\Cref{tab:dec10,tab:dec20,tab:dec30} give every setting of the floor-control runs of \cref{sec:floor}; \cref{tab:dec-adakv} gives the AdaKV-EA decomposition runs. In the floor-control runs, the history window was five probes, so NQ and SQuAD use 15 of the 20 (55 of the 60) questions per document of \cref{tab:main}, and their \kvzip{} accuracies differ slightly from it.

\input{revision_tables}

\section{Checks on Mistral-NeMo, NQ}
\label{app:nemo}
\Cref{tab:nemo} collects the checks summarized in \cref{sec:nemo}. ``\hapc{}, 0 probes'' runs \kvzip{}'s scores and budgets through our masking code.

\paragraph{The \kvzip{} authors' implementation.} We ran the authors' code (\url{https://github.com/snu-mllab/KVzip}, commit \texttt{5d84729}) in its own pinned environment (PyTorch 2.3.0, Transformers 4.51.3, flash-attention 2.7.4) on NVIDIA L4 GPUs, on the same NQ pages and questions. Their code supports Llama, Qwen and Gemma-3; for Mistral models we added a branch that uses their Llama attention function (Mistral's attention has the same structure, and Mistral-NeMo has no sliding window), the Mistral chat format and a padding token. Because a 12B model needs several 24\,GB GPUs, we also moved three helper tensors (a causal mask, the per-layer scores and the keep masks) to the GPU of the layer that uses them; none of these changes touches how entries are scored, ranked or kept. Their pipeline uses its own prompt, and with the full cache it answers 99.3\% (Mistral-NeMo) and 93.5\% (Llama-3.1-8B) of our context-dependent questions correctly. On Llama-3.1-8B, which their code supports directly, it agrees with KVPress (86.7 / 88.4 / 80.7\% vs.\ 84.9 / 87.9 / 84.6\% at 30 / 20 / 10\%; no difference is significant, and the two give the same correctness on 90--95\% of questions). The leakage-free questions are those of \cref{app:leak}. Mistral-NeMo's configuration has no sliding window (\texttt{sliding\_window: null}), a head dimension of 128, a hidden size of 5,120 and 32 attention heads; the KVPress \kvzip{} code reads the head dimension from the attention module (128), as the model itself does.

\begin{table}[H]
\centering
\caption{Mistral-NeMo-12B on NQ: accuracy (\%) on context-dependent questions, all from the final run unless noted.}
\label{tab:nemo}
\small
\begin{tabular}{l ccc}
\toprule
& 10\% & 20\% & 30\% \\
\midrule
\kvzip{} (KVPress) & 27.8 & 32.1 & 55.0 \\
\kvzip{} (authors' code, ported to Mistral) & 28.1 & 37.8 & 54.5 \\
\hapc{}, 0 probes (\kvzip{} scores, budgets; our masking) & 26.2 & 33.6 & 55.3 \\
\kvzip{} + \hapc{} budgets only & 37.3 & 53.2 & 77.0 \\
\kvzip{} + \hapc{} & 69.7 & 85.7 & 91.2 \\
\midrule
Empty answers, \kvzip{} (\% of questions) & 23.5 & 13.4 & 1.6 \\
Empty answers, \kvzip{} + \hapc{} (\% of questions) & 1.1 & 0.0 & 0.5 \\
\midrule
\multicolumn{4}{l}{\textit{At 20\%:}} \\
\multicolumn{4}{l}{\quad Other methods: \ea{} 62.1, Beyond RAG (FS) 70.1,} \\
\multicolumn{4}{l}{\quad TaskPress-style 70.5, \kvzip{} scores with equal budgets 70.8} \\
\multicolumn{4}{l}{\quad Pages over 16K tokens: \kvzip{} 5.6 (KVPress), 14.4 (authors' code)} \\
\multicolumn{4}{l}{\quad Empty answers with the authors' code: 17.6\% of questions} \\
\multicolumn{4}{l}{\quad Leakage-free questions: \kvzip{} 32.3, \kvzip{} + \hapc{} 81.1} \\
\multicolumn{4}{l}{\quad Pages better / equal / worse: 28 / 7 / 3} \\
\multicolumn{4}{l}{\quad Pages over 16K tokens that are better: 19 of 20} \\
\multicolumn{4}{l}{\quad RULER-16K: \kvzip{} 57.6, \kvzip{} + \hapc{} 92.1} \\
\midrule
\multicolumn{4}{l}{\textit{Full-cache accuracy on all questions (Mistral-7B / Mistral-NeMo):}} \\
\multicolumn{4}{l}{\quad NQ 56.4 / 50.1 (51.7 on Mistral-7B's 32 pages); SQuAD 66.1 / 68.7;} \\
\multicolumn{4}{l}{\quad RULER-4K 88.5 / 93.5; RULER-16K 70.4 / 75.4} \\
\bottomrule
\end{tabular}
\end{table}

\section{Parametric-Memory Control}
\label{app:leak}
For every context-dependent question we answer once more with the full cache but with the gold evidence span and every occurrence of any gold answer string masked in all heads. Questions answered correctly in this condition (NQ: 19.3\%, 33.5\%, 27.4\%, 33.7\%, 27.2\% for Llama-3.2-3B, Llama-3.1-8B, Mistral-7B, Mistral-NeMo and Gemma-3; SQuAD: 5.4\%, 7.3\%, 10.3\%, 9.3\%, 6.9\%) are removed, and the comparison of the final runs (\cref{tab:main}) is repeated on the remaining ``strict'' questions.
\begin{table}[H]
\centering
\caption{\kvzip{} + \hapc{} minus \kvzip{} (points) at a 20\% budget on all context-dependent questions and on strict questions.}
\label{tab:leak}
\small
\begin{tabular}{l cc cc}
\toprule
& \multicolumn{2}{c}{NQ} & \multicolumn{2}{c}{SQuAD} \\
\cmidrule(lr){2-3}\cmidrule(lr){4-5}
Model & All & Strict & All & Strict \\
\midrule
Llama-3.2-3B     & $+19.1$ & $+19.8$ & $+7.8$ & $+8.2$ \\
Llama-3.1-8B     & $-1.9$ & $-3.5$ & $+1.9$ & $+2.0$ \\
Mistral-7B       & $+13.2$ & $+12.2$ & $+2.6$ & $+2.8$ \\
Mistral-NeMo-12B & $+53.7$ & $+48.8$ & $+3.4$ & $+4.1$ \\
Gemma-3-12B      & $+7.4$ & $+3.6$ & $-6.8$ & $-7.3$ \\
\bottomrule
\end{tabular}
\end{table}

\section{Robustness}
\label{app:robust}
\paragraph{Number of probes with fixed weights.} \Cref{tab:fixedw} holds $\alpha=0.5$ and $\beta_N=0.125$ fixed for every probe count, on NQ and SQuAD for all five models (these runs use the same questions as \cref{tab:main}; with five probes their predictions are identical to the paper's \hapc{} for every model except Llama-3.2-3B, whose run-to-run variation is described below).

\begin{table}[H]
\centering
\caption{Mean gain over \kvzip{} (points) for $N$ probes with the mixing weights held fixed, 10 settings (5 models $\times$ \{NQ, SQuAD\}). Last column: ten probes with the weights changing with $N$ ($\alpha_N=0.33$, $\beta_N=0.167$), as in the main runs.}
\label{tab:fixedw}
\small
\begin{tabular}{l ccccc}
\toprule
Budget & $N{=}1$ & $N{=}3$ & $N{=}5$ & $N{=}10$ & $N{=}10$, weights vary \\
\midrule
10\% & $+12.1$ & $+14.7$ & $+15.0$ & $+14.9$ & $+14.9$ \\
20\% & $+9.1$ & $+9.3$ & $+9.7$ & $+9.2$ & $+9.4$ \\
30\% & $+7.3$ & $+7.3$ & $+7.5$ & $+7.4$ & $+7.1$ \\
\bottomrule
\end{tabular}
\end{table}

\paragraph{Size of the floor.} \Cref{tab:floor-share} varies the share of the equal split in \cref{eq:floor}, with \kvzip{}'s token scores and no probes, in the 20 floor-control settings.

\begin{table}[H]
\centering
\caption{Mean gain over \kvzip{} (points) of the floor for several shares of the equal split, 20 settings, and of the probes' budget correction (12.5\%) for comparison. A share of 100\% gives every head the same budget.}
\label{tab:floor-share}
\small
\begin{tabular}{l ccccc}
\toprule
Budget & 5\% & 12.5\% & 25\% & 100\% & Probe budgets \\
\midrule
10\% & $+5.1$ & $+7.5$ & $+6.9$ & $-29.2$ & $+8.1$ \\
20\% & $+2.8$ & $+3.8$ & $+4.5$ & $-25.5$ & $+4.9$ \\
30\% & $+1.2$ & $+2.6$ & $+3.4$ & $-18.5$ & $+3.9$ \\
\bottomrule
\end{tabular}
\end{table}

\paragraph{Probe sets with weights that change with $N$ (Llama-3.2-3B, 20\% budget, gain over \kvzip{}).} Generic, $N{=}1/3/5/10$: NQ $+13.1/+17.5/+19.3/+20.8$, SQuAD $+5.7/+8.0/+7.8/+8.2$. Reworded set, $N{=}5/10$: NQ $+17.6/+20.5$, SQuAD $+8.0/+8.1$. Self-written by the model, $N{=}5/10$: NQ $+20.3/+22.5$, SQuAD $+8.2/+7.7$. One task description: NQ $+13.7$, SQuAD $+5.2$. These numbers come from a separate run of the same protocol (\kvzip{} at 20\%: 70.4\% on NQ, 81.4\% on SQuAD).
\paragraph{Gemma-3-12B, SQuAD.} Gain over \kvzip{} at 10/20/30\%: budgets only $+6.0/+1.6/+0.3$; \hapc{} with five probes $+3.2/-6.8/+0.3$; with ten probes and changing weights $+2.3/-12.0/-2.8$. With fixed weights at 20\%: $-7.3$, $-6.5$, $-6.8$ and $-7.6$ with 1, 3, 5 and 10 probes.
\paragraph{Real past questions.} \hapc{} was first designed for documents queried repeatedly, using the attention of real past questions as the signal. With Llama-3.2-3B at 20\%, averaged over four NQ and three SQuAD question orders, 20 real past questions give $+16.3$ (NQ) and $+8.0$ (SQuAD), comparable with five generic probes in matching runs ($+17.6$ and $+7.2$); for Llama-3.1-8B on NQ, real past questions give no gain either ($-0.6$ to $-3.7$ points with five of them). Generic probes therefore remove the need for query logs.
\paragraph{Second question sample.} With a second draw of evaluation questions from the same NQ pages (about a quarter of the questions differ), the gains at 10/20/30\% are $+22.7/+18.2/+8.1$ (Llama-3.2-3B), $-1.1/+0.9/+4.4$ (Llama-3.1-8B) and $+16.7/+12.0/+10.9$ (Mistral-7B).
\paragraph{$\beta$ sensitivity.} On the 10 NQ tuning pages with Llama-3.1-8B, $\beta \in \{0.1, 0.25, 0.5, 1.0\}$ gives mixed results at 10--20\% (between $-7.6$ and $+5.5$ points) and $+7$ to $+12$ points at 30\%; no value is consistently better than the pre-selected $\beta=0.25$ across budgets and probe counts.
\paragraph{Run-to-run variation and a fixed bug.} One run of Mistral-NeMo on NQ gave \hapc{} 61.1 / 82.2 / 89.9\% at 10 / 20 / 30\%, against 69.7 / 85.7 / 91.2\% in the final run, with identical \kvzip{} results (27.8 / 32.1 / 55.0\%). Methods that use no probes agreed on every prediction between the two runs; only probe-based methods differed. That run was the only one that measured the parametric-memory control (\cref{app:leak}) before the probes. The control answers questions with masked keys, and KVPress keeps the head-wise mask on each attention module until the next prefill; the probe step runs over the existing cache without a prefill, so its attention was measured under the last question's mask. We now clear the mask after every masked answer and before the probe step; a unit test reproduces the effect with the old code and shows that the fix removes it. Rerunning that run's settings with the fix, and the final run's settings, gives predictions identical to the final run for every method, budget and probe count. The floor-control runs reproduce the final runs' \kvzip{}, \hapc{} and budgets-only predictions on all shared questions for every model except Llama-3.2-3B (85--96\% identical), whose context-dependent question set differs by about 2\% between runs. No number in the main tables comes from the affected run.

\end{document}

%% file: full_results.tex
\begin{table}[H]
\centering
\caption{NQ: accuracy (\%) on context-dependent questions at 10 / 20 / 30\% KV budgets. Bold: best per column. For \kvzip{} + \hapc{}, $^{+}$ ($^{-}$) marks a significant gain (loss) over \kvzip{} (95\% paired bootstrap). $^\dagger$Query-aware method run without the question. $^\ddagger$Reimplementation. $^\S$Sets its own compression ratio (\cref{app:full}). $^{*}$Completed on only some documents. ``--'': not run.}
\label{tab:full-nq}
\scriptsize
\setlength{\tabcolsep}{2.2pt}
\resizebox{\linewidth}{!}{%
\begin{tabular}{l ccc ccc ccc ccc ccc}
\toprule
& \multicolumn{3}{c}{Llama-3.2-3B} & \multicolumn{3}{c}{Llama-3.1-8B} & \multicolumn{3}{c}{Mistral-7B} & \multicolumn{3}{c}{Mistral-NeMo-12B} & \multicolumn{3}{c}{Gemma-3-12B} \\
\cmidrule(lr){2-4}\cmidrule(lr){5-7}\cmidrule(lr){8-10}\cmidrule(lr){11-13}\cmidrule(lr){14-16}
Method & 10\% & 20\% & 30\% & 10\% & 20\% & 30\% & 10\% & 20\% & 30\% & 10\% & 20\% & 30\% & 10\% & 20\% & 30\% \\
\midrule
KVzip & 61.1 & 71.0 & 82.8 & \textbf{84.6} & \textbf{87.9} & 84.9 & 72.0 & 78.7 & 81.6 & 27.8 & 32.1 & 55.0 & 39.6 & 77.7 & 87.7 \\
Expected Attention & 54.6 & 65.5 & 74.2 & 52.4 & 63.9 & 70.6 & 68.5 & 71.2 & 76.4 & 39.5 & 62.1 & 74.8 & 38.1 & 43.6 & 56.2 \\
AdaKV-EA & 59.8 & 72.7 & 82.3 & 56.2 & 69.5 & 73.7 & 69.5 & 79.4 & 80.3 & 34.2 & 53.7 & 70.9 & 28.2 & 40.8 & 52.9 \\
CriticalKV-Ada & 60.7 & 70.5 & 80.8 & 58.5 & 72.0 & 86.6 & 69.8 & 80.9 & 88.3 & 17.3 & 28.7 & 34.8 & -- & -- & -- \\
Compactor & 55.5 & 72.6 & 84.2 & 53.7 & 72.5 & 84.5 & 61.8 & 72.5 & 84.0 & 36.0 & 51.9 & 69.9 & 53.4 & 64.2 & 72.4 \\
KeyDiff & 48.2 & 69.1 & 82.0 & 43.6 & 64.9 & 76.7 & 62.8 & 76.3 & 79.0 & 29.1 & 40.8 & 46.2 & -- & -- & -- \\
K-norm & 38.2 & 51.7 & 64.7 & 39.8 & 48.1 & 59.9 & 32.2 & 44.0 & 52.3 & 18.9 & 28.3 & 40.3 & -- & -- & -- \\
KVzap & -- & -- & -- & 46.7 & 66.1 & 75.4 & -- & -- & -- & -- & -- & -- & -- & -- & -- \\
DuoAttention$^{\S}$ & -- & -- & -- & 35.6 & 42.2 & 81.2 & 34.3 & 46.7 & 50.2 & -- & -- & -- & -- & -- & -- \\
SnapKV$^\dagger$ & 29.6 & 44.0 & 56.5 & 38.9 & 48.5 & 59.0 & 46.8 & 55.3 & 69.8 & 44.2 & 56.5 & 69.8 & 39.2 & 48.9 & 52.0 \\
TOVA$^\dagger$ & 25.1 & 44.3 & 55.3 & 37.2 & 43.6 & 49.0 & 54.1 & 65.8 & 75.0 & 46.5 & 57.3 & 71.7 & -- & -- & -- \\
StreamingLLM & 23.7 & 28.0 & 34.3 & 33.6 & 37.8 & 38.8 & 28.5 & 34.6 & 35.6 & 14.8 & 24.8 & 35.1 & -- & -- & -- \\
\midrule
TaskPress-style$^\ddagger$ & 59.0 & 68.8 & 84.6 & 53.5 & 71.8 & 80.6 & 55.2 & 72.3 & 76.8 & 40.2 & 70.5 & 74.0 & 61.8 & 74.4 & 81.6 \\
Beyond RAG (ZS)$^\ddagger$ & 54.7 & 69.0 & 75.8 & 41.7 & 56.2 & 75.9 & 47.8 & 64.7 & 73.0 & 37.6 & 65.9 & 70.5 & 58.6 & 79.4 & 81.4 \\
Beyond RAG (FS)$^\ddagger$ & 55.2 & 71.2 & 81.7 & 59.7 & 73.9 & 80.7 & 63.7 & 71.0 & 72.2 & 40.4 & 70.1 & 74.4 & 61.3 & 77.1 & 80.0 \\
HeadKV$^\ddagger$ (best pool) & 63.9 & 81.0 & 88.6 & 59.5 & 81.7 & \textbf{87.7} & 82.4 & 89.3 & 90.2 & 37.1 & 57.8 & 74.4 & 53.4 & 78.5 & 87.5 \\
\midrule
KVzip + HAPC budgets only & 79.5 & 80.9 & 88.4 & 79.0 & 82.3 & 83.5 & 87.4 & 90.0 & \textbf{91.2} & 37.3 & 53.2 & 77.0 & 45.9 & 84.4 & 88.3 \\
\rowcolor{gray!15}
KVzip + HAPC & \textbf{83.5}$^{+}$ & \textbf{90.1}$^{+}$ & \textbf{91.6}$^{+}$ & 77.9 & 86.0 & 86.7 & \textbf{88.1}$^{+}$ & \textbf{91.9}$^{+}$ & \textbf{91.2}$^{+}$ & \textbf{69.7}$^{+}$ & \textbf{85.7}$^{+}$ & \textbf{91.2}$^{+}$ & \textbf{72.8}$^{+}$ & \textbf{85.0} & \textbf{95.8}$^{+}$ \\
\bottomrule
\end{tabular}}
\end{table}

\begin{table}[H]
\centering
\caption{SQuAD: accuracy (\%) on context-dependent questions at 10 / 20 / 30\% KV budgets. Bold: best per column. For \kvzip{} + \hapc{}, $^{+}$ ($^{-}$) marks a significant gain (loss) over \kvzip{} (95\% paired bootstrap). $^\dagger$Query-aware method run without the question. $^\ddagger$Reimplementation. $^\S$Sets its own compression ratio (\cref{app:full}). $^{*}$Completed on only some documents. ``--'': not run.}
\label{tab:full-squad}
\scriptsize
\setlength{\tabcolsep}{2.2pt}
\resizebox{\linewidth}{!}{%
\begin{tabular}{l ccc ccc ccc ccc ccc}
\toprule
& \multicolumn{3}{c}{Llama-3.2-3B} & \multicolumn{3}{c}{Llama-3.1-8B} & \multicolumn{3}{c}{Mistral-7B} & \multicolumn{3}{c}{Mistral-NeMo-12B} & \multicolumn{3}{c}{Gemma-3-12B} \\
\cmidrule(lr){2-4}\cmidrule(lr){5-7}\cmidrule(lr){8-10}\cmidrule(lr){11-13}\cmidrule(lr){14-16}
Method & 10\% & 20\% & 30\% & 10\% & 20\% & 30\% & 10\% & 20\% & 30\% & 10\% & 20\% & 30\% & 10\% & 20\% & 30\% \\
\midrule
KVzip & 56.2 & 81.3 & 85.0 & 80.4 & 94.1 & 94.8 & 77.2 & 89.5 & 92.0 & 57.4 & 82.5 & 88.7 & 20.5 & 72.8 & 89.9 \\
Expected Attention & 21.6 & 36.3 & 49.7 & 23.3 & 41.3 & 59.0 & 25.4 & 41.2 & 54.5 & 22.3 & 38.5 & 52.5 & 24.2 & 39.1 & 52.1 \\
AdaKV-EA & 22.2 & 38.4 & 53.7 & 25.5 & 45.7 & 64.5 & 29.9 & 50.9 & 67.6 & 24.6 & 43.3 & 62.1 & 22.5 & 34.7 & 47.9 \\
CriticalKV-Ada & 23.6 & 41.3 & 57.4 & 26.2 & 50.2 & 70.6 & 34.2 & 55.9 & 72.5 & 21.8 & 41.3 & 56.1 & -- & -- & -- \\
Compactor & 29.1 & 50.9 & 67.1 & 36.2 & 61.0 & 75.7 & 35.1 & 55.1 & 66.7 & 35.7 & 55.8 & 70.1 & 30.8 & 51.3 & 63.3 \\
KeyDiff & 21.8 & 39.4 & 52.1 & 22.9 & 40.4 & 54.6 & 23.3 & 35.2 & 47.4 & 24.9 & 40.7 & 54.0 & -- & -- & -- \\
K-norm & 10.6 & 17.8 & 24.1 & 12.0 & 21.1 & 30.7 & 12.0 & 16.8 & 20.2 & 9.5 & 14.9 & 23.2 & -- & -- & -- \\
KVzap & -- & -- & -- & 32.4 & 61.2 & 75.0 & -- & -- & -- & -- & -- & -- & -- & -- & -- \\
DuoAttention$^{\S}$ & -- & -- & -- & 12.2 & 25.1 & 84.2 & 13.9 & 18.5 & 28.9 & -- & -- & -- & -- & -- & -- \\
SnapKV$^\dagger$ & 16.7 & 22.3 & 32.2 & 17.5 & 27.1 & 37.2 & 18.7 & 28.4 & 37.6 & 20.4 & 30.0 & 40.3 & 16.8 & 25.6 & 36.1 \\
TOVA$^\dagger$ & 15.4 & 26.2 & 37.4 & 16.0 & 28.9 & 41.4 & 20.0 & 30.2 & 41.6 & 19.9 & 32.9 & 43.9 & -- & -- & -- \\
StreamingLLM & 16.9 & 26.2 & 36.5 & 17.1 & 26.3 & 36.5 & 18.5 & 28.3 & 37.2 & 14.6 & 24.0 & 34.3 & -- & -- & -- \\
\midrule
TaskPress-style$^\ddagger$ & 19.2 & 32.6 & 44.0 & 21.1 & 38.4 & 52.4 & 22.9 & 35.5 & 46.5 & 22.8 & 37.3 & 48.8 & 39.2 & 56.6 & 68.0 \\
Beyond RAG (ZS)$^\ddagger$ & 19.0 & 32.2 & 42.7 & 20.1 & 34.1 & 48.6 & 20.8 & 32.1 & 41.5 & 19.7 & 32.1 & 44.4 & 38.3 & 56.7 & 67.0 \\
Beyond RAG (FS)$^\ddagger$ & 20.7 & 36.0 & 47.2 & 23.8 & 40.5 & 56.1 & 22.7 & 35.5 & 45.6 & 24.2 & 36.6 & 49.6 & 37.5 & 56.7 & 66.0 \\
HeadKV$^\ddagger$ (best pool) & 57.1 & 79.1 & 87.9 & 72.7 & 89.3 & 94.8 & 70.2 & 84.4 & 88.8 & 65.0 & 82.0 & 88.3 & \textbf{39.5} & 67.8 & 82.3 \\
\midrule
KVzip + HAPC budgets only & 70.8 & 85.3 & 90.6 & \textbf{84.4} & 94.5 & 95.5 & 84.3 & 91.5 & \textbf{94.1} & \textbf{80.9} & \textbf{88.0} & \textbf{90.8} & 26.4 & \textbf{74.4} & \textbf{90.1} \\
\rowcolor{gray!15}
KVzip + HAPC & \textbf{71.4}$^{+}$ & \textbf{89.1}$^{+}$ & \textbf{92.9}$^{+}$ & 83.1$^{+}$ & \textbf{96.0}$^{+}$ & \textbf{96.7}$^{+}$ & \textbf{85.1}$^{+}$ & \textbf{92.1}$^{+}$ & 92.7 & 77.1$^{+}$ & 85.9 & 88.0 & 23.7$^{+}$ & 66.0$^{-}$ & \textbf{90.1} \\
\bottomrule
\end{tabular}}
\end{table}

\begin{table}[H]
\centering
\caption{RULER-4K: accuracy (\%) on context-dependent questions at 10 / 20 / 30\% KV budgets. Bold: best per column. For \kvzip{} + \hapc{}, $^{+}$ ($^{-}$) marks a significant gain (loss) over \kvzip{} (95\% paired bootstrap). $^\dagger$Query-aware method run without the question. $^\ddagger$Reimplementation. $^\S$Sets its own compression ratio (\cref{app:full}). $^{*}$Completed on only some documents. ``--'': not run.}
\label{tab:full-ruler4k}
\scriptsize
\setlength{\tabcolsep}{2.2pt}
\resizebox{\linewidth}{!}{%
\begin{tabular}{l ccc ccc ccc ccc ccc}
\toprule
& \multicolumn{3}{c}{Llama-3.2-3B} & \multicolumn{3}{c}{Llama-3.1-8B} & \multicolumn{3}{c}{Mistral-7B} & \multicolumn{3}{c}{Mistral-NeMo-12B} & \multicolumn{3}{c}{Gemma-3-12B} \\
\cmidrule(lr){2-4}\cmidrule(lr){5-7}\cmidrule(lr){8-10}\cmidrule(lr){11-13}\cmidrule(lr){14-16}
Method & 10\% & 20\% & 30\% & 10\% & 20\% & 30\% & 10\% & 20\% & 30\% & 10\% & 20\% & 30\% & 10\% & 20\% & 30\% \\
\midrule
KVzip & 69.8 & 81.9 & 90.7 & 84.1 & \textbf{97.8} & 98.7 & 81.7 & \textbf{93.3} & \textbf{96.4} & 86.1 & 97.9 & \textbf{98.7} & 44.5 & 83.5 & 94.5 \\
Expected Attention & 13.0 & 21.9 & 34.9 & 12.9 & 29.7 & 46.6 & 5.4 & 13.4 & 23.7 & 5.5 & 18.1 & 22.8 & 8.9 & 15.3 & 25.8 \\
AdaKV-EA & 13.0 & 26.0 & 38.1 & 15.1 & 37.5 & 51.3 & 8.0 & 20.5 & 29.0 & 9.7 & 24.1 & 37.1 & 6.8 & 14.4 & 20.3 \\
CriticalKV-Ada & 13.5 & 30.2 & 45.1 & 15.5 & 39.7 & 59.5 & 12.1 & 21.9 & 31.2 & 8.0 & 21.5 & 40.9 & 7.2 & 16.5 & 27.5 \\
Compactor & 47.0 & 61.9 & 72.6 & 56.0 & 66.8 & 75.4 & 39.3 & 54.5 & 66.5 & 57.4 & 68.4 & 74.7 & \textbf{56.8} & 68.6 & 78.0 \\
KeyDiff & 58.1 & 65.6 & 73.0 & 55.2 & 69.0 & 75.4 & 41.5 & 51.3 & 68.3 & 46.4 & 67.5 & 76.4 & 22.9 & 47.5 & 62.3 \\
K-norm & 12.1 & 17.2 & 24.7 & 8.6 & 14.7 & 22.8 & 3.6 & 10.7 & 17.4 & 0.4 & 3.8 & 8.9 & 3.0 & 3.8 & 11.0 \\
KVzap & -- & -- & -- & 42.2 & 58.6 & 67.2 & -- & -- & -- & -- & -- & -- & -- & -- & -- \\
DuoAttention$^{\S}$ & -- & -- & -- & 13.4 & 21.1 & 94.0 & 10.3 & 12.9 & 29.5 & -- & -- & -- & -- & -- & -- \\
SnapKV$^\dagger$ & 10.2 & 19.1 & 24.2 & 13.8 & 22.8 & 32.8 & 6.7 & 17.4 & 24.1 & 9.7 & 19.8 & 27.4 & 19.9 & 32.6 & 37.7 \\
TOVA$^\dagger$ & 17.7 & 46.0 & 54.0 & 21.1 & 43.5 & 57.8 & 18.3 & 37.1 & 48.7 & 10.5 & 37.1 & 53.2 & 10.2 & 36.0 & 56.8 \\
StreamingLLM & 10.2 & 19.5 & 28.4 & 16.4 & 21.6 & 28.4 & 16.5 & 21.9 & 28.1 & 16.5 & 25.7 & 32.1 & 18.6 & 26.3 & 33.5 \\
\midrule
TaskPress-style$^\ddagger$ & 30.7 & 54.4 & 60.9 & 25.0 & 41.4 & 56.0 & 14.7 & 31.7 & 36.6 & 15.2 & 30.4 & 39.7 & 36.0 & 55.1 & 66.9 \\
Beyond RAG (ZS)$^\ddagger$ & 26.5 & 45.6 & 54.0 & 25.9 & 39.2 & 50.9 & 12.1 & 25.0 & 30.8 & 5.5 & 17.7 & 31.6 & 26.3 & 47.0 & 60.6 \\
Beyond RAG (FS)$^\ddagger$ & 27.4 & 52.6 & 59.5 & 28.9 & 40.5 & 54.7 & 18.8 & 35.3 & 35.7 & 19.8 & 35.0 & 45.1 & 30.1 & 44.5 & 60.2 \\
HeadKV$^\ddagger$ (best pool) & 67.9 & 85.1 & 91.2 & 74.6 & 88.4 & 97.8 & 57.1 & 84.4 & 91.5 & 78.9 & 92.8 & 98.3 & 46.2 & 79.7 & 90.3 \\
\midrule
KVzip + HAPC budgets only & 73.5 & 87.9 & 93.5 & 85.3 & 97.4 & \textbf{99.1} & \textbf{82.6} & \textbf{93.3} & 93.8 & 86.9 & \textbf{98.3} & 98.3 & 45.8 & 84.7 & 96.2 \\
\rowcolor{gray!15}
KVzip + HAPC & \textbf{74.4} & \textbf{88.8}$^{+}$ & \textbf{94.0}$^{+}$ & \textbf{86.6} & \textbf{97.8} & \textbf{99.1} & 78.6 & 92.0 & 94.2 & \textbf{87.3} & 95.4$^{-}$ & 97.0 & 50.8$^{+}$ & \textbf{90.7}$^{+}$ & \textbf{96.6} \\
\bottomrule
\end{tabular}}
\end{table}

\begin{table}[H]
\centering
\caption{RULER-16K: accuracy (\%) on context-dependent questions at 10 / 20 / 30\% KV budgets. Bold: best per column. For \kvzip{} + \hapc{}, $^{+}$ ($^{-}$) marks a significant gain (loss) over \kvzip{} (95\% paired bootstrap). $^\dagger$Query-aware method run without the question. $^\ddagger$Reimplementation. $^\S$Sets its own compression ratio (\cref{app:full}). $^{*}$Completed on only some documents. ``--'': not run.}
\label{tab:full-ruler16k}
\scriptsize
\setlength{\tabcolsep}{2.2pt}
\resizebox{\linewidth}{!}{%
\begin{tabular}{l ccc ccc ccc ccc ccc}
\toprule
& \multicolumn{3}{c}{Llama-3.2-3B} & \multicolumn{3}{c}{Llama-3.1-8B} & \multicolumn{3}{c}{Mistral-7B} & \multicolumn{3}{c}{Mistral-NeMo-12B} & \multicolumn{3}{c}{Gemma-3-12B} \\
\cmidrule(lr){2-4}\cmidrule(lr){5-7}\cmidrule(lr){8-10}\cmidrule(lr){11-13}\cmidrule(lr){14-16}
Method & 10\% & 20\% & 30\% & 10\% & 20\% & 30\% & 10\% & 20\% & 30\% & 10\% & 20\% & 30\% & 10\% & 20\% & 30\% \\
\midrule
KVzip & 58.2 & 79.3 & 87.5 & 86.3 & 93.2 & \textbf{99.1} & 76.5 & 85.5 & 90.5 & 37.2 & 57.6 & 78.5 & 38.5 & 71.3 & 85.6 \\
Expected Attention & 19.0 & 29.9 & 37.0 & 16.4 & 25.6 & 35.6 & 6.7 & 13.4 & 19.0 & 3.1 & 6.3 & 12.6 & 12.8 & 17.4 & 28.7 \\
AdaKV-EA & 20.1 & 31.0 & 42.9 & 16.4 & 28.8 & 40.6 & 11.2 & 16.8 & 26.8 & 2.6 & 9.4 & 20.9 & 12.8 & 22.6 & 23.6 \\
CriticalKV-Ada & 22.3 & 39.1 & 48.9 & 16.4 & 34.7 & 53.0 & 9.5 & 18.4 & 35.8 & 2.1 & 11.5 & 36.1 & 15.9 & 22.6 & 30.3 \\
Compactor & 53.3 & 69.6 & 79.9 & 62.6 & 74.0 & 80.8 & 40.8 & 55.9 & 59.8 & 44.0 & 61.3 & 68.1 & 56.9 & 62.1 & 71.8 \\
KeyDiff & 67.4 & 73.9 & 80.4 & 69.9 & 74.0 & 77.6 & 57.5 & 68.2 & 70.9 & 33.5 & 49.2 & 61.3 & 30.8 & 48.7 & 57.9 \\
K-norm & 17.9 & 25.0 & 28.8 & 23.3 & 27.4 & 34.2 & 10.1 & 17.9 & 18.4 & 0.5 & 2.6 & 8.9 & 1.5 & 1.5 & 4.1 \\
KVzap & -- & -- & -- & 39.3 & 59.4 & 75.3 & -- & -- & -- & -- & -- & -- & -- & -- & -- \\
DuoAttention$^{\S}$ & -- & -- & -- & 9.1 & 11.9 & 84.0 & 8.9 & 8.4 & 13.4 & -- & -- & -- & -- & -- & -- \\
SnapKV$^\dagger$ & 18.5 & 24.5 & 34.2 & 20.5 & 29.7 & 37.9 & 14.5 & 19.0 & 21.8 & 10.5 & 20.9 & 27.2 & 25.6 & 29.7 & 33.8 \\
TOVA$^\dagger$ & 44.0 & 56.0 & 62.5 & 49.3 & 63.9 & 65.3 & 39.1 & 50.8 & 61.5 & 18.8 & 35.1 & 50.3 & 28.7 & 46.7 & 54.4 \\
StreamingLLM & 8.2 & 16.8 & 27.7 & 7.8 & 14.2 & 24.2 & 10.1 & 12.8 & 21.2 & 0.0 & 0.5 & 4.2 & 12.3 & 17.4 & 28.2 \\
\midrule
TaskPress-style$^\ddagger$ & 46.7 & 51.6 & 62.0 & 46.6 & 61.2 & 68.0 & 22.3 & 28.5 & 31.3 & 19.9 & 34.0 & 44.5 & 45.1 & 55.4 & 66.2 \\
Beyond RAG (ZS)$^\ddagger$ & 39.7 & 53.8 & 66.3 & 40.6 & 56.2 & 66.2 & 20.1 & 22.3 & 28.5 & 13.6 & 21.5 & 28.3 & 36.9 & 52.8 & 59.0 \\
Beyond RAG (FS)$^\ddagger$ & 48.9 & 61.4 & 66.8 & 48.4 & 60.7 & 68.0 & 22.9 & 31.3 & 37.4 & 26.2 & 38.7 & 43.5 & 40.0 & 51.3 & 59.0 \\
HeadKV$^\ddagger$ (best pool) & 71.2 & 87.5 & 94.0 & 75.3 & 90.4 & 95.9 & 61.5 & 78.2 & 86.0 & 51.8 & 70.2 & 86.4 & 47.2 & 73.3 & 83.6 \\
\midrule
KVzip + HAPC budgets only & 73.9 & 86.4 & \textbf{94.6} & 87.2 & 96.8 & 98.2 & 77.1 & 87.7 & \textbf{94.4} & 58.6 & 77.5 & 88.5 & 41.5 & 73.3 & 86.2 \\
\rowcolor{gray!15}
KVzip + HAPC & \textbf{80.4}$^{+}$ & \textbf{89.7}$^{+}$ & 92.9$^{+}$ & \textbf{91.8}$^{+}$ & \textbf{98.2}$^{+}$ & 98.2 & \textbf{84.9}$^{+}$ & \textbf{89.4} & 93.3 & \textbf{79.1}$^{+}$ & \textbf{92.1}$^{+}$ & \textbf{96.9}$^{+}$ & \textbf{58.5}$^{+}$ & \textbf{81.5}$^{+}$ & \textbf{91.8}$^{+}$ \\
\bottomrule
\end{tabular}}
\end{table}

\begin{table}[H]
\centering
\caption{\hapc{} on AdaKV-EA at all budgets: accuracy (\%), base $\to$ base + \hapc{}. $^{+}$ ($^{-}$): significant gain (loss), 95\% paired bootstrap.}
\label{tab:full-adakv}
\small
\begin{tabular}{ll ccc}
\toprule
Model & Benchmark & 10\% & 20\% & 30\% \\
\midrule
Llama-3.2-3B & NQ & 58.9 $\to$ 62.7 & 71.0 $\to$ 77.6$^{+}$ & 81.2 $\to$ 82.5 \\
 & SQuAD & 22.0 $\to$ 23.1 & 38.3 $\to$ 38.8 & 53.1 $\to$ 52.1 \\
 & RULER-4K & 13.0 $\to$ 20.5$^{+}$ & 24.7 $\to$ 29.3 & 37.7 $\to$ 46.5$^{+}$ \\
 & RULER-16K & 20.7 $\to$ 38.0$^{+}$ & 31.5 $\to$ 45.1$^{+}$ & 44.0 $\to$ 57.1$^{+}$ \\
\midrule
Llama-3.1-8B & NQ & 57.8 $\to$ 56.2 & 68.8 $\to$ 68.6 & 73.7 $\to$ 77.8 \\
 & SQuAD & 25.6 $\to$ 25.0 & 45.7 $\to$ 45.6 & 64.5 $\to$ 63.6 \\
 & RULER-4K & 14.2 $\to$ 19.4$^{+}$ & 37.9 $\to$ 35.3 & 52.2 $\to$ 53.0 \\
 & RULER-16K & 16.4 $\to$ 30.6$^{+}$ & 29.7 $\to$ 40.6$^{+}$ & 41.1 $\to$ 61.6$^{+}$ \\
\midrule
Mistral-7B & NQ & 70.1 $\to$ 75.6 & 79.8 $\to$ 82.3 & 79.7 $\to$ 86.5$^{+}$ \\
 & SQuAD & 30.1 $\to$ 29.0 & 50.7 $\to$ 46.5$^{-}$ & 67.8 $\to$ 63.9$^{-}$ \\
 & RULER-4K & 8.0 $\to$ 13.4$^{+}$ & 20.1 $\to$ 22.8 & 29.5 $\to$ 30.8 \\
 & RULER-16K & 10.1 $\to$ 18.4$^{+}$ & 15.6 $\to$ 25.1$^{+}$ & 26.3 $\to$ 30.2 \\
\midrule
Mistral-NeMo-12B & NQ & 33.9 $\to$ 64.5$^{+}$ & 54.4 $\to$ 79.0$^{+}$ & 70.7 $\to$ 87.1$^{+}$ \\
 & SQuAD & 24.5 $\to$ 26.8$^{+}$ & 42.7 $\to$ 44.9 & 62.0 $\to$ 61.9 \\
 & RULER-4K & 8.9 $\to$ 8.4 & 24.1 $\to$ 24.5 & 37.1 $\to$ 39.2 \\
 & RULER-16K & 3.1 $\to$ 8.9$^{+}$ & 9.4 $\to$ 16.8$^{+}$ & 20.9 $\to$ 34.0$^{+}$ \\
\midrule
Gemma-3-12B & NQ & 28.4 $\to$ 63.5$^{+}$ & 40.2 $\to$ 71.5$^{+}$ & 52.4 $\to$ 80.4$^{+}$ \\
 & SQuAD & 22.5 $\to$ 24.6$^{+}$ & 34.6 $\to$ 40.1$^{+}$ & 47.7 $\to$ 52.5$^{+}$ \\
 & RULER-4K & 6.8 $\to$ 14.8$^{+}$ & 14.4 $\to$ 24.6$^{+}$ & 19.9 $\to$ 37.3$^{+}$ \\
 & RULER-16K & 11.8 $\to$ 27.7$^{+}$ & 23.1 $\to$ 33.8$^{+}$ & 24.1 $\to$ 40.5$^{+}$ \\
\bottomrule
\end{tabular}
\end{table}

%% file: revision_tables.tex
\begin{table}[H]
\centering
\caption{Gain over \kvzip{} (points) at a 10\% budget in each setting of the revision runs: floor (no probes), probe budgets, probe tokens, floor + probe tokens, \hapc{}. \kvzip{} is its accuracy (\%) in the same run. Bold: significant gain; underlined: significant loss (95\% paired bootstrap over documents).}
\label{tab:dec10}
\small
\begin{tabular}{ll c ccccc}
\toprule
Model & Benchmark & \kvzip{} & Floor & Budgets & Tokens & Floor + tok. & \hapc{} \\
\midrule
Llama-3.2-3B & NQ & 61.0 & $\mathbf{+20.1}$ & $\mathbf{+20.4}$ & $+1.8$ & $\mathbf{+19.4}$ & $\mathbf{+21.0}$ \\
 & SQuAD & 56.9 & $\mathbf{+14.0}$ & $\mathbf{+13.9}$ & $\mathbf{+5.0}$ & $\mathbf{+15.1}$ & $\mathbf{+14.4}$ \\
 & RULER-4K & 69.6 & $\mathbf{+4.7}$ & $\mathbf{+4.7}$ & $\mathbf{+4.7}$ & $\mathbf{+5.1}$ & $+4.7$ \\
 & RULER-16K & 57.9 & $\mathbf{+14.2}$ & $\mathbf{+15.3}$ & $+4.4$ & $\mathbf{+21.9}$ & $\mathbf{+21.9}$ \\
\addlinespace[2pt]
Llama-3.1-8B & NQ & 78.5 & $-1.0$ & $-0.7$ & $-2.4$ & $+4.6$ & $-1.1$ \\
 & SQuAD & 79.9 & $\mathbf{+3.8}$ & $\mathbf{+4.2}$ & $\mathbf{+2.1}$ & $\mathbf{+2.9}$ & $\mathbf{+2.9}$ \\
 & RULER-4K & 84.1 & $+0.9$ & $+1.3$ & $\mathbf{+3.9}$ & $+3.4$ & $+2.6$ \\
 & RULER-16K & 86.3 & $0.0$ & $+0.9$ & $+1.8$ & $\mathbf{+5.0}$ & $\mathbf{+5.5}$ \\
\addlinespace[2pt]
Mistral-7B & NQ & 71.8 & $\mathbf{+17.8}$ & $\mathbf{+15.5}$ & $+3.8$ & $\mathbf{+16.3}$ & $\mathbf{+16.7}$ \\
 & SQuAD & 76.4 & $\mathbf{+7.5}$ & $\mathbf{+7.6}$ & $\mathbf{+3.0}$ & $\mathbf{+7.4}$ & $\mathbf{+8.8}$ \\
 & RULER-4K & 81.7 & $+1.8$ & $+0.9$ & $\underline{-5.4}$ & $-3.1$ & $-3.1$ \\
 & RULER-16K & 76.5 & $0.0$ & $+0.6$ & $+3.9$ & $\mathbf{+9.5}$ & $\mathbf{+8.4}$ \\
\addlinespace[2pt]
Mistral-NeMo-12B & NQ & 26.4 & $+5.4$ & $\mathbf{+13.8}$ & $+2.6$ & $\mathbf{+28.3}$ & $\mathbf{+36.3}$ \\
 & SQuAD & 56.8 & $\mathbf{+22.2}$ & $\mathbf{+23.7}$ & $\mathbf{+2.6}$ & $\mathbf{+16.4}$ & $\mathbf{+20.0}$ \\
 & RULER-4K & 86.1 & $+2.5$ & $+0.8$ & $\mathbf{+3.8}$ & $+1.7$ & $+1.3$ \\
 & RULER-16K & 37.2 & $\mathbf{+19.9}$ & $\mathbf{+21.5}$ & $\underline{-6.8}$ & $\mathbf{+31.9}$ & $\mathbf{+41.9}$ \\
\addlinespace[2pt]
Gemma-3-12B & NQ & 43.9 & $\mathbf{+8.9}$ & $\mathbf{+6.5}$ & $\mathbf{+27.6}$ & $\mathbf{+27.1}$ & $\mathbf{+29.5}$ \\
 & SQuAD & 20.6 & $\mathbf{+6.4}$ & $\mathbf{+6.3}$ & $-0.1$ & $\mathbf{+3.7}$ & $\mathbf{+2.9}$ \\
 & RULER-4K & 44.5 & $+2.5$ & $+1.3$ & $+5.9$ & $+4.7$ & $\mathbf{+6.4}$ \\
 & RULER-16K & 38.5 & $-0.5$ & $+3.1$ & $\mathbf{+19.5}$ & $\mathbf{+17.9}$ & $\mathbf{+20.0}$ \\
\midrule
Mean & & 61.7 & $+7.5$ & $+8.1$ & $+4.1$ & $+12.0$ & $+13.0$ \\
\bottomrule
\end{tabular}
\end{table}

\begin{table}[H]
\centering
\caption{Gain over \kvzip{} (points) at a 20\% budget in each setting of the revision runs: floor (no probes), probe budgets, probe tokens, floor + probe tokens, \hapc{}. \kvzip{} is its accuracy (\%) in the same run. Bold: significant gain; underlined: significant loss (95\% paired bootstrap over documents).}
\label{tab:dec20}
\small
\begin{tabular}{ll c ccccc}
\toprule
Model & Benchmark & \kvzip{} & Floor & Budgets & Tokens & Floor + tok. & \hapc{} \\
\midrule
Llama-3.2-3B & NQ & 72.5 & $\mathbf{+6.7}$ & $\mathbf{+6.2}$ & $+0.1$ & $\mathbf{+14.1}$ & $\mathbf{+15.9}$ \\
 & SQuAD & 81.7 & $\mathbf{+3.6}$ & $\mathbf{+3.9}$ & $+1.2$ & $\mathbf{+6.8}$ & $\mathbf{+7.3}$ \\
 & RULER-4K & 83.2 & $\mathbf{+3.7}$ & $\mathbf{+4.2}$ & $+1.9$ & $\mathbf{+5.1}$ & $\mathbf{+7.0}$ \\
 & RULER-16K & 78.7 & $\mathbf{+7.1}$ & $\mathbf{+6.6}$ & $-1.6$ & $\mathbf{+8.2}$ & $\mathbf{+9.8}$ \\
\addlinespace[2pt]
Llama-3.1-8B & NQ & 85.2 & $-3.2$ & $-2.3$ & $-1.1$ & $+3.1$ & $+0.9$ \\
 & SQuAD & 93.9 & $-0.1$ & $+0.2$ & $-0.5$ & $\mathbf{+1.4}$ & $\mathbf{+1.6}$ \\
 & RULER-4K & 97.8 & $+0.4$ & $-0.4$ & $+0.4$ & $0.0$ & $0.0$ \\
 & RULER-16K & 93.2 & $\mathbf{+3.7}$ & $\mathbf{+3.7}$ & $\mathbf{+3.7}$ & $\mathbf{+4.6}$ & $\mathbf{+5.0}$ \\
\addlinespace[2pt]
Mistral-7B & NQ & 78.6 & $\mathbf{+10.4}$ & $\mathbf{+12.5}$ & $+4.9$ & $\mathbf{+11.2}$ & $\mathbf{+12.0}$ \\
 & SQuAD & 89.2 & $\mathbf{+2.3}$ & $\mathbf{+2.4}$ & $+0.5$ & $\mathbf{+2.6}$ & $\mathbf{+2.8}$ \\
 & RULER-4K & 93.3 & $-0.9$ & $0.0$ & $-0.4$ & $-2.7$ & $-1.3$ \\
 & RULER-16K & 85.5 & $+2.8$ & $+2.2$ & $+0.6$ & $+2.8$ & $+3.9$ \\
\addlinespace[2pt]
Mistral-NeMo-12B & NQ & 30.6 & $\mathbf{+11.2}$ & $\mathbf{+20.3}$ & $\mathbf{+34.5}$ & $\mathbf{+47.0}$ & $\mathbf{+52.7}$ \\
 & SQuAD & 82.0 & $\mathbf{+4.8}$ & $\mathbf{+5.6}$ & $+1.6$ & $+2.0$ & $+3.4$ \\
 & RULER-4K & 97.9 & $+0.8$ & $+0.4$ & $\underline{-2.5}$ & $\underline{-2.5}$ & $\underline{-2.5}$ \\
 & RULER-16K & 57.6 & $\mathbf{+13.1}$ & $\mathbf{+19.9}$ & $\mathbf{+17.3}$ & $\mathbf{+34.0}$ & $\mathbf{+34.6}$ \\
\addlinespace[2pt]
Gemma-3-12B & NQ & 78.2 & $\mathbf{+5.9}$ & $\mathbf{+6.8}$ & $\mathbf{+9.8}$ & $\mathbf{+12.0}$ & $\mathbf{+12.2}$ \\
 & SQuAD & 72.4 & $\mathbf{+2.0}$ & $\mathbf{+1.7}$ & $\underline{-7.2}$ & $\underline{-5.6}$ & $\underline{-6.8}$ \\
 & RULER-4K & 83.5 & $+0.8$ & $+1.3$ & $\mathbf{+7.2}$ & $+4.2$ & $\mathbf{+7.2}$ \\
 & RULER-16K & 71.3 & $+1.5$ & $+2.1$ & $\mathbf{+7.2}$ & $\mathbf{+11.3}$ & $\mathbf{+10.3}$ \\
\midrule
Mean & & 80.3 & $+3.8$ & $+4.9$ & $+3.9$ & $+8.0$ & $+8.8$ \\
\bottomrule
\end{tabular}
\end{table}

\begin{table}[H]
\centering
\caption{Gain over \kvzip{} (points) at a 30\% budget in each setting of the revision runs: floor (no probes), probe budgets, probe tokens, floor + probe tokens, \hapc{}. \kvzip{} is its accuracy (\%) in the same run. Bold: significant gain; underlined: significant loss (95\% paired bootstrap over documents).}
\label{tab:dec30}
\small
\begin{tabular}{ll c ccccc}
\toprule
Model & Benchmark & \kvzip{} & Floor & Budgets & Tokens & Floor + tok. & \hapc{} \\
\midrule
Llama-3.2-3B & NQ & 81.9 & $+3.4$ & $\mathbf{+5.1}$ & $+0.1$ & $\mathbf{+6.0}$ & $\mathbf{+8.7}$ \\
 & SQuAD & 85.6 & $\mathbf{+4.3}$ & $\mathbf{+5.3}$ & $\mathbf{+1.2}$ & $\mathbf{+5.9}$ & $\mathbf{+7.3}$ \\
 & RULER-4K & 91.6 & $+2.3$ & $+2.3$ & $-0.5$ & $+2.3$ & $+1.9$ \\
 & RULER-16K & 87.4 & $\mathbf{+6.6}$ & $\mathbf{+7.1}$ & $+1.6$ & $+3.3$ & $\mathbf{+5.5}$ \\
\addlinespace[2pt]
Llama-3.1-8B & NQ & 83.0 & $+0.1$ & $+1.4$ & $+1.4$ & $-0.9$ & $+4.4$ \\
 & SQuAD & 94.6 & $+0.1$ & $\mathbf{+0.8}$ & $\mathbf{+0.9}$ & $\mathbf{+1.8}$ & $\mathbf{+1.9}$ \\
 & RULER-4K & 98.7 & $+0.9$ & $+0.4$ & $+0.9$ & $+0.9$ & $+0.4$ \\
 & RULER-16K & 99.1 & $-0.9$ & $-0.9$ & $-0.9$ & $-0.9$ & $-0.9$ \\
\addlinespace[2pt]
Mistral-7B & NQ & 81.3 & $\mathbf{+9.0}$ & $\mathbf{+11.2}$ & $\mathbf{+6.4}$ & $\mathbf{+11.2}$ & $\mathbf{+10.9}$ \\
 & SQuAD & 92.4 & $+0.7$ & $\mathbf{+2.0}$ & $\underline{-1.7}$ & $\mathbf{+1.7}$ & $+0.3$ \\
 & RULER-4K & 96.4 & $\underline{-2.7}$ & $\underline{-2.7}$ & $-0.9$ & $\underline{-2.7}$ & $-2.2$ \\
 & RULER-16K & 90.5 & $+1.1$ & $\mathbf{+3.9}$ & $+0.6$ & $+1.7$ & $+2.8$ \\
\addlinespace[2pt]
Mistral-NeMo-12B & NQ & 48.8 & $\mathbf{+13.2}$ & $\mathbf{+26.7}$ & $\mathbf{+30.0}$ & $\mathbf{+41.0}$ & $\mathbf{+40.9}$ \\
 & SQuAD & 88.5 & $\mathbf{+2.3}$ & $+1.8$ & $-2.1$ & $-1.4$ & $-1.0$ \\
 & RULER-4K & 98.7 & $-0.4$ & $-0.4$ & $-1.3$ & $-1.3$ & $-1.7$ \\
 & RULER-16K & 78.5 & $\mathbf{+5.8}$ & $\mathbf{+9.9}$ & $\mathbf{+11.0}$ & $\mathbf{+16.2}$ & $\mathbf{+18.3}$ \\
\addlinespace[2pt]
Gemma-3-12B & NQ & 88.0 & $+2.6$ & $+0.1$ & $+5.0$ & $\mathbf{+10.5}$ & $\mathbf{+7.9}$ \\
 & SQuAD & 89.4 & $\mathbf{+1.7}$ & $+0.9$ & $+0.8$ & $+1.0$ & $+0.4$ \\
 & RULER-4K & 94.5 & $0.0$ & $+1.7$ & $+1.7$ & $+1.7$ & $+2.1$ \\
 & RULER-16K & 85.6 & $+1.5$ & $+0.5$ & $+4.1$ & $\mathbf{+6.7}$ & $\mathbf{+6.2}$ \\
\midrule
Mean & & 87.7 & $+2.6$ & $+3.9$ & $+2.9$ & $+5.2$ & $+5.7$ \\
\bottomrule
\end{tabular}
\end{table}

\begin{table}[H]
\centering
\caption{AdaKV-EA base: gain over the base (points), budgets only / tokens only / both, from the earlier decomposition runs (base and variants in the same run).}
\label{tab:dec-adakv}
\small
\resizebox{\linewidth}{!}{%
\begin{tabular}{l cc cc}
\toprule
& \multicolumn{2}{c}{10\% budget} & \multicolumn{2}{c}{20\% budget} \\
\cmidrule(lr){2-3}\cmidrule(lr){4-5}
Model & NQ & RULER-16K & NQ & RULER-16K \\
\midrule
Llama-3.2-3B & $-0.1$ / $+5.0$ / $+3.8$ & $-0.5$ / $+17.9$ / $+17.4$ & $+0.6$ / $+6.8$ / $+6.6$ & $-2.2$ / $+10.9$ / $+13.6$ \\
Llama-3.1-8B & $-0.5$ / $-1.4$ / $-1.6$ & $+0.9$ / $+15.1$ / $+14.2$ & $-1.7$ / $-0.9$ / $-0.3$ & $-2.7$ / $+13.7$ / $+11.0$ \\
Mistral-7B & $-1.3$ / $+5.7$ / $+5.5$ & $+1.1$ / $+7.8$ / $+8.4$ & $-0.6$ / $+2.9$ / $+2.5$ & $0.0$ / $+8.4$ / $+9.5$ \\
Mistral-NeMo-12B & $+5.5$ / $+31.2$ / $+30.6$ & $0.0$ / $+5.2$ / $+5.8$ & $+4.4$ / $+22.4$ / $+24.6$ & $0.0$ / $+7.3$ / $+7.3$ \\
Gemma-3-12B & $-0.6$ / $+34.3$ / $+35.1$ & $+1.5$ / $+16.4$ / $+15.9$ & $0.0$ / $+32.6$ / $+31.3$ & $-0.5$ / $+10.3$ / $+10.8$ \\
\bottomrule
\end{tabular}}
\end{table}